\documentclass[11pt,a4paper]{article}
\usepackage[super,sort&compress]{natbib}
\usepackage{crnjepa_nmi}

\title{ZYMA: falsification-driven self-evolving modeling across multi-scale biocatalysis}
\author{%
  \raggedright
  {\sffamily\fontsize{9.6}{13.8}\selectfont\color{CRNInk}
    Yu~Wang\textsuperscript{1},\hspace{0.45em}%
    Hao~Li\textsuperscript{1},\hspace{0.45em}%
    Gongbo~Zhang\textsuperscript{1},\hspace{0.45em}%
    Jingjie~Zhang\textsuperscript{2},\hspace{0.45em}%
    Liuzhenghao~Lv\textsuperscript{1},\hspace{0.45em}%
    Shenyao~Peng\textsuperscript{1},\hspace{0.45em}%
    Yutian~Liu\textsuperscript{1},\hspace{0.45em}%
    Li~Yuan\textsuperscript{1,*},\hspace{0.45em}%
    Yuyang~Liu\textsuperscript{1,*}\hspace{0.45em}and~Yonghong~Tian\textsuperscript{1,*}}\\[0.65em]
  {\sffamily\fontsize{9.0}{12.5}\selectfont\color{CRNMuted}
    \textsuperscript{1}Peking University, Beijing, China}\\[0.12em]
  {\sffamily\fontsize{9.0}{12.5}\selectfont\color{CRNMuted}
    \textsuperscript{2}The Chinese University of Hong Kong, Hong Kong SAR, China}\\[0.35em]
  {\sffamily\fontsize{8.9}{12}\selectfont\color{CRNMuted}
    \textsuperscript{*}Correspondence: Li Yuan (co-corresponding author); Yuyang Liu (co-corresponding author);
    Yonghong Tian (lead corresponding author).}%
}
\date{}
\hypersetup{pdftitle={ZYMA: falsification-driven self-evolving modeling across multi-scale biocatalysis},
  pdfauthor={Yu Wang; Hao Li; Gongbo Zhang; Jingjie Zhang; Liuzhenghao Lv; Shenyao Peng; Yutian Liu; Li Yuan; Yuyang Liu; Yonghong Tian}}

\begin{document}
\maketitle

\begin{abstract}
Self-evolving AI agents are rapidly reshaping scientific discovery by automating hypothesis generation, code synthesis and iterative experimentation, yet their breakthroughs remain largely confined to domains with deterministic mathematical verifiers or static tool orchestration. Living chemistry poses a far harder frontier: enzymatic catalysis governs molecular fate across twelve orders of magnitude---from sub-\aa ngstr\"om electron rearrangements and mutant-resolved kinetics to isoform selectivity and multistep metabolism---where no single neural architecture spans all physical regimes and autonomous agents optimizing empirical scores without falsification systematically mistake dataset artifacts for generalizable physical laws. Here we present \textit{ZYMA}, a falsification-driven, self-evolving modeling framework that treats physical representations and model designs themselves as falsifiable hypotheses: every candidate proposed by the agent must survive adversarial stress tests on unseen molecular scaffolds, low-homology enzymes, unseen enzyme families and cross-study splits, promoting only compact solutions that generalize while archiving refuted shortcuts to prevent their recurrence under strict blind-test isolation. Over 832 autonomous generations encompassing more than 5,200 research episodes and 240 explicitly falsified hypotheses, ZYMA outperforms domain specialists on 32 of 34 benchmarks spanning elementary mechanisms and active-site localization, enzyme kinetics and optimal conditions, functional annotation and cytochrome P450 selectivity, and multistep metabolic fate and tandem mass spectrometry, decisively surpasses conventional greedy autonomous search on unseen chemistry, and reveals how each physical scale selects distinct inductive biases. Transferred zero-shot across 46,893 experimentally labelled external entities and 511,582 human metabolites, ZYMA localizes orphan active pockets strictly from sequence beyond evolutionary conservation, sharpens parent-conditioned environmental MS/MS suspect screening without regression and stratifies clinical CYP-interaction liabilities across chemical mechanisms.
\end{abstract}

Over the past decade, artificial intelligence has reshaped computational biology and chemistry through foundation models for biomolecular structure prediction, affinity modeling and protein representation learning \citep{abramson2024alphafold3,passaro2025boltz2,hayes2025esm3,su2024saprot}. Yet translating such static backbones into accurate predictors across diverse experimental regimes still relies on human researchers to handcraft domain architectures, engineer physical features and diagnose failures. Building on tool-using and self-reflective language agents \citep{yao2023react,schick2023toolformer,shinn2023reflexion}, self-evolving AI agents represent a next methodological step by automating the modeling loop itself---generating hypotheses, synthesizing executable code and iteratively refining algorithms from empirical feedback \citep{romeraparedes2024funsearch,novikov2025alphaevolve,yamada2025aiscientistv2}. In mathematics, algorithm design and software engineering, evolutionary coding agents such as FunSearch and AlphaEvolve (alongside self-modifying systems such as the Darwin G\"odel Machine) have discovered faster algorithms, improved hardware designs and upgraded code scaffolds because deterministic, noise-free verifiers score every candidate exactly \citep{romeraparedes2024funsearch,novikov2025alphaevolve,zhang2025dgm}. In experimental chemistry and biology, however, autonomous discovery has followed a distinct trajectory. Landmark agents and self-driving laboratory frameworks (including Coscientist, ChemCrow, Virtual Lab, AI Co-Scientist, Biomni and Robin) excel at planning syntheses, coordinating virtual research teams and orchestrating curated tools or wet-lab protocols, yet leave the underlying predictive models static \citep{boiko2023coscientist,bran2024chemcrow,tom2024sdl,swanson2025virtuallab,gottweis2025aicoscientist,huang2025biomni,ghareeb2026robin}.

Extending autonomous model evolution from formal verifiers into empirical life science is nowhere more consequential than in enzymatic catalysis. Enzymes accelerate chemical transformations by many orders of magnitude with exquisite regio- and stereoselectivity, driving cellular metabolism, sustainable green biomanufacturing, clinical drug bioactivation and microbial degradation of environmental pollutants \citep{lauko2025serinehydrolases}. Unlike static macromolecular folding, living chemistry is inherently dynamic and spans twelve orders of magnitude in space and time. Understanding and predicting molecular fate therefore requires unifying four tightly coupled regimes: sub-\aa ngstr\"om active-site electron rearrangements and catalytic residue localization \citep{ribeiro2018mcsa}; millisecond-to-second turnover kinetics ($k_{\mathrm{cat}}$, $K_m$, $K_i$), mutational epistasis and optimal physicochemical conditions ($\mathrm{pH}_{\mathrm{opt}}$, $T_{\mathrm{opt}}$); evolutionary enzyme functional annotation, cofactor coupling and cytochrome P450 isoform selectivity; and hours-long multistep metabolic pathways paired with gas-phase tandem mass spectrometry to identify unknown transformation products in complex mixtures.

Decades of computational chemistry and enzymology have produced powerful specialist tools within each of these niches. Advances span computer-aided organic synthesis and reaction prediction \citep{corey1969computer,szymkuc2016casp,coley2018casp,segler2018planning,schwaller2019molecular,wang2023retroexplainer,xu2025rxngraphormer}, elementary electron-pushing mechanism solvers \citep{bradshaw2019electro,bi2021nerf,joung2025flower,kuo2025ezsolver,hartley2026mechfind}, active-site, kinetic and biophysical predictors \citep{li2022dlkcat,li2022deepet,wang2024easifa,boorla2025catpred,wang2025catapro,gado2025ephod}, enzyme function and substrate-scope models \citep{probst2022ecreact,heid2023enzymemap,yu2023clean,kroll2023esp,yang2024care,hua2024reactzyme,narayan2025biocatset,liu2026enzymecage}, automated reaction-network and metabolic-fate pipelines \citep{kirchmair2015predicting,gao2016rmg,unsleber2020exploration,wen2023crn,klucznik2024hopcat,szymkuc2024multicomponent,krzeszewski2025mechanisticnetworks,djoumboufeunang2019biotransformer,debruynkops2021gloryx,hafner2024envipath,mayahi2026fairtps,gruber2026}, and tandem mass-spectrometric annotation models \citep{duhrkop2019sirius,stravs2022msnovelist,goldman2023mist,goldman2024iceberg,nowatzky2025fiora,bushuiev2025dreams,brungs2025msnlib,wang2026iceberg2}. Yet despite remarkable progress within isolated benchmarks, a fundamental biochemical barrier prevents any monolithic neural architecture or fixed toolset from unifying biocatalysis. Distinct physical scales obey different constraints: elementary active-site catalysis is governed by short-range stereoelectronic alignment and exact local electron conservation, whereas optimal pH and temperature emerge from global protein-folding stability and surface-charge networks. At evolutionary scales, isoform selectivity depends on subtle pocket geometry differentiating closely related paralogs, while multistep metabolic cascades and gas-phase fragmentation demand exact stoichiometric mass balance and collision-energy-dependent dissociation physics.

Compounding this scale mismatch, real-world biochemical, clinical and environmental records confront pervasive four-dimensional experimental incompleteness \citep{toniato2021noise,tu2023predictivechemistry,jablonka2024predictivechemistry,joung2026reactionreview}. First, database entries routinely omit atom-bearing cofactors, conjugation donors, dioxygen, solvent species and protonation states (\textit{inventory incompleteness}), preventing closed-world atom-balanced formalisms from initializing without environmental hypotheses. Second, critical catalytic and analytical metadata (including enzyme EC classifications, active-site mutations, pH, temperature or mass-spectrometric collision energies) are frequently missing or coarse-grained (\textit{context incompleteness}), despite controlling regioselectivity and product distributions. Third, curated repositories typically archive parent substrates and terminal endpoints while omitting transient intermediates, coupled redox steps and side branches (\textit{horizon incompleteness}). Finally, analytical instruments detect only species above sensitivity thresholds (\textit{observation incompleteness}), meaning that unrecorded molecules cannot safely be treated as confirmed negatives. Closed-world single-step formalisms and static specialist predictors alone therefore cannot reconcile missing inventories, noisy assays and cross-scale dynamics.

Simply unleashing an evolutionary coding agent across these heterogeneous benchmarks encounters a second, statistical barrier. Unlike formal mathematical verifiers where a higher score guarantees a mathematically valid advance, experimental biochemical datasets are sparse, unevenly curated and noisy. More critically, real scientific discovery requires generalization across severe distribution shifts, including unseen molecular scaffolds, low-homology orphan enzymes, uncharacterized enzyme families and distinct laboratory assay protocols. When an autonomous agent greedily optimizes a scalar metric on fixed in-distribution validation splits over hundreds of iterations, prolonged search inevitably induces an adaptive validation mirage: candidate pipelines accumulate over-parameterized model stacks, exploit subtle covariate leakage or memorize dataset-specific shortcuts that raise validation scores while degrading on genuinely unseen chemistry. Recent systematic evaluations confirm this vulnerability at scale, documenting severe chemical overconfidence in frontier language models \citep{mirza2025chembench} and brittle multi-step reasoning in autonomous biological agents \citep{mitchener2025bixbench}. Overcoming both the biochemical and statistical barriers requires reframing autonomous modeling itself: rather than treating validation accuracy as an infallible oracle, candidate physical representations and model designs must be formulated and tested as falsifiable scientific hypotheses.

\begin{figure*}[p]
\centering
\includegraphics[width=\textwidth,height=0.75\textheight,keepaspectratio]{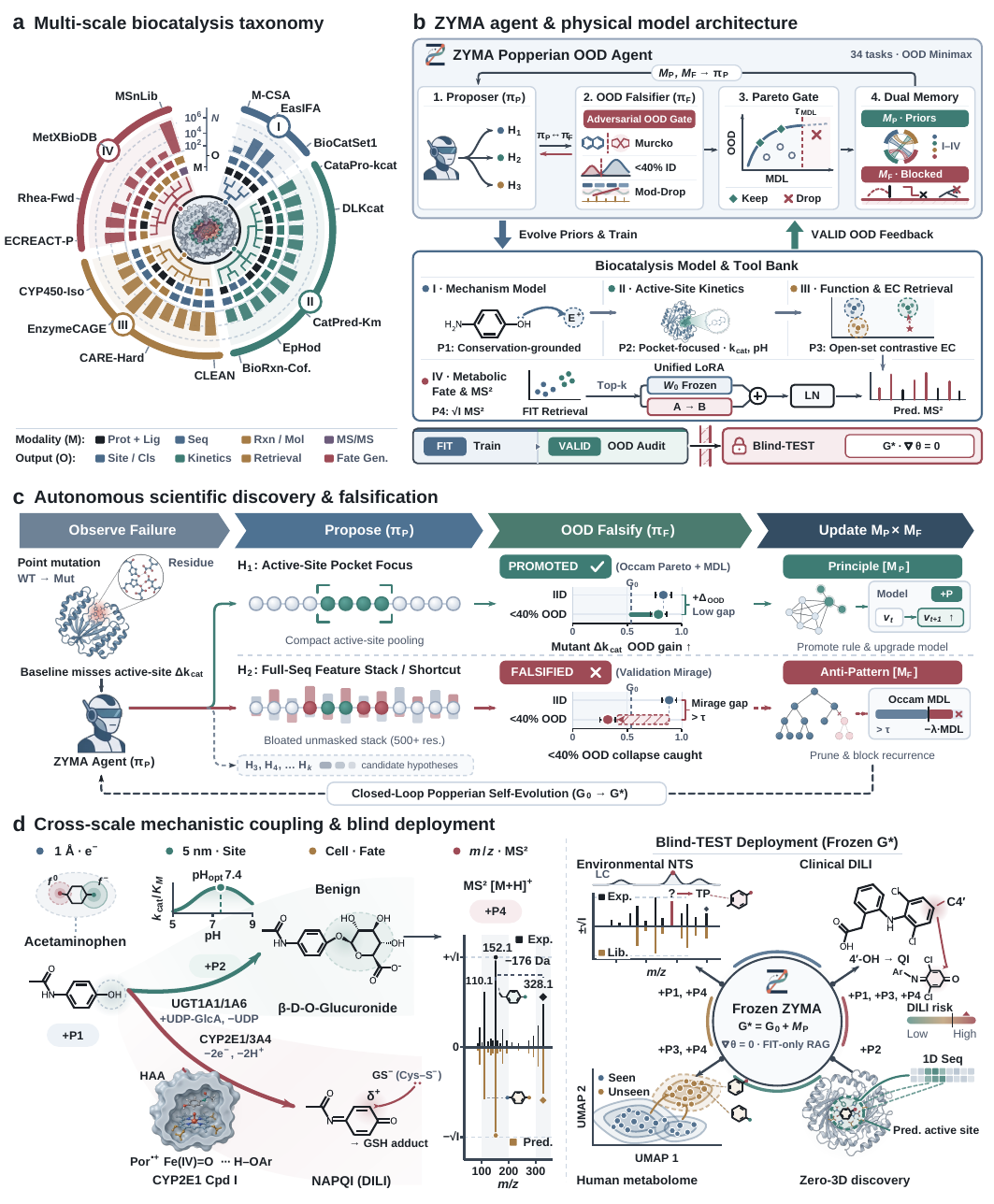}
\caption{\textbf{ZYMA couples falsification-driven self-evolution with scale-matched physical modeling in biocatalysis.} \textbf{a}, Taxonomy of the $34$ enzymatic benchmarks across $16$ dataset families grouped into four physical scales: Scale~I (active-site mechanisms and catalytic residues), Scale~II (steady-state kinetics, mutational turnover and optimal physicochemical conditions), Scale~III (functional annotation, substrate specificity and cytochrome P450 isoform selectivity) and Scale~IV (multistep metabolic pathways, biodegradation and tandem mass spectrometry, $\mathrm{MS}^2$). Outer radial bars indicate dataset size ($\log_{10} N$); inner tracks denote input modalities ($M$) and output task types ($O$). \textbf{b}, Autonomous Popperian out-of-distribution (OOD) discovery loop: \textbf{1}, hypothesis proposer ($\pi_P$) generates candidate representations and architectural mutations ($H_1, H_2, H_3, \dots$); \textbf{2}, adversarial OOD falsifier ($\pi_F$) evaluates candidates across unseen Bemis--Murcko scaffolds, $<40\%$ sequence-identity homologs, disjoint enzyme families and modality-dropout splits; \textbf{3}, complexity-aware Pareto gating applies linear minimum-description-length (OOD--MDL) regularization; and \textbf{4}, dual-channel memory ($\mathcal{M}_P \times \mathcal{M}_F$) archives promoted priors ($\mathcal{M}_P$) and rejected failure patterns ($\mathcal{M}_F$). Evolution is isolated from held-out test sets (FIT/VALID/Blind-TEST; $G^*$, $\nabla\theta=0$) and converges onto four scale-specific modules: conservation-grounded mechanisms (P1), pocket- and protein-scale kinetics (P2), scale-matched evolutionary retrieval (P3), and stoichiometric metabolic rollouts with $\sqrt{I}$ $\mathrm{MS}^2$ fragmentation (P4). \textbf{c}, Representative falsification episode on mutational kinetics ($\Delta k_{\mathrm{cat}}$): relative to baseline $G_0$, $\pi_F$ promotes a compact active-site pooling model ($H_1$) into $\mathcal{M}_P$ ($v_t \to v_{t+1}$) and rejects an over-parameterized full-sequence stack ($H_2$) with an elevated validation--OOD gap into $\mathcal{M}_F$. \textbf{d}, Left, multi-scale acetaminophen example spanning active-site electronic reactivity ($1\text{ \AA}$), UGT1A1/1A6 versus CYP2E1/3A4 competition at $\mathrm{pH}_{\mathrm{opt}}=7.4$ ($5\text{ nm}$), $\beta$-D-$O$-glucuronide versus NAPQI/glutathione pathways, and $\pm\sqrt{I}$ $\mathrm{MS}^2$ fragmentation ($m/z~328.1 \to 152.1 \to 110.1$). Right, zero-shot frozen deployment ($G^* = G_0 + \mathcal{M}_P$, $\nabla\theta=0$) in environmental non-target screening, clinical CYP liability (diclofenac $4'\text{-OH}\to\text{quinone imine}$), the human metabolome and sequence-only active-site prediction.}
\label{fig:framework}
\end{figure*}

Here we present \textit{ZYMA}, a falsification-driven, self-evolving modeling framework evaluated across thirty-four multi-scale enzymatic benchmarks, $46{,}893$ experimentally labelled external entities and a $511{,}582$-metabolite human metabolome atlas (Fig.~\ref{fig:framework}a--d). To resolve the biochemical and statistical barriers jointly, ZYMA builds upon four human-specified, scale-matched physical modeling primitives---conservation-grounded elementary electron-flow reasoning, pocket- and protein-scale kinetic ensembles, L2-normalized multi-homolog cosine retrieval, and stoichiometric metabolic rollout paired with gas-phase fragmentation models---within an outer autonomous proposer--falsifier loop that governs representation selection, cross-scale routing and code/data self-diagnosis (Fig.~\ref{fig:framework}b). Behind strictly isolated blind test sets, every candidate representation or architectural modification proposed by the agent must withstand adversarial out-of-distribution stress tests spanning unseen molecular scaffolds, low-homology enzymes, unseen enzyme families and cross-study splits (Fig.~\ref{fig:framework}c). Complexity-aware gating promotes only compact, generalizable designs into positive scientific memory while archiving falsified hypotheses in negative memory so previously refuted shortcuts cannot recur. Over $832$ autonomous generations, ZYMA outperforms domain baselines on $32$ of $34$ benchmarks ($27.3\%$ median relative error reduction across all $34$ tasks)---including surpassing 3D-structure active-site predictors strictly from sequence and lifting open-set enzyme-family accuracy from $0.013$ to $0.191$---while outperforming greedy autonomous search and distinguishing inductive-bias-limited regimes from empirical experimental observability ceilings. Finally, in retrospective external evaluations, frozen models transfer zero-shot to real-world tasks: recovering ligand-binding pockets across thousands of X-ray crystal structures beyond evolutionary conservation, improving parent-conditioned tandem mass-spectrometric identification of environmental transformation products, and stratifying clinical cytochrome P450 metabolic and interaction liabilities across post-training 2024--2025 FDA approvals and the human metabolome (Fig.~\ref{fig:framework}d).

\section*{Results}

\subsection*{Multi-scale generalization and mechanistic structure in biocatalysis}

\begin{figure*}[t!]
\centering
\includegraphics[width=\textwidth,height=0.64\textheight,keepaspectratio]{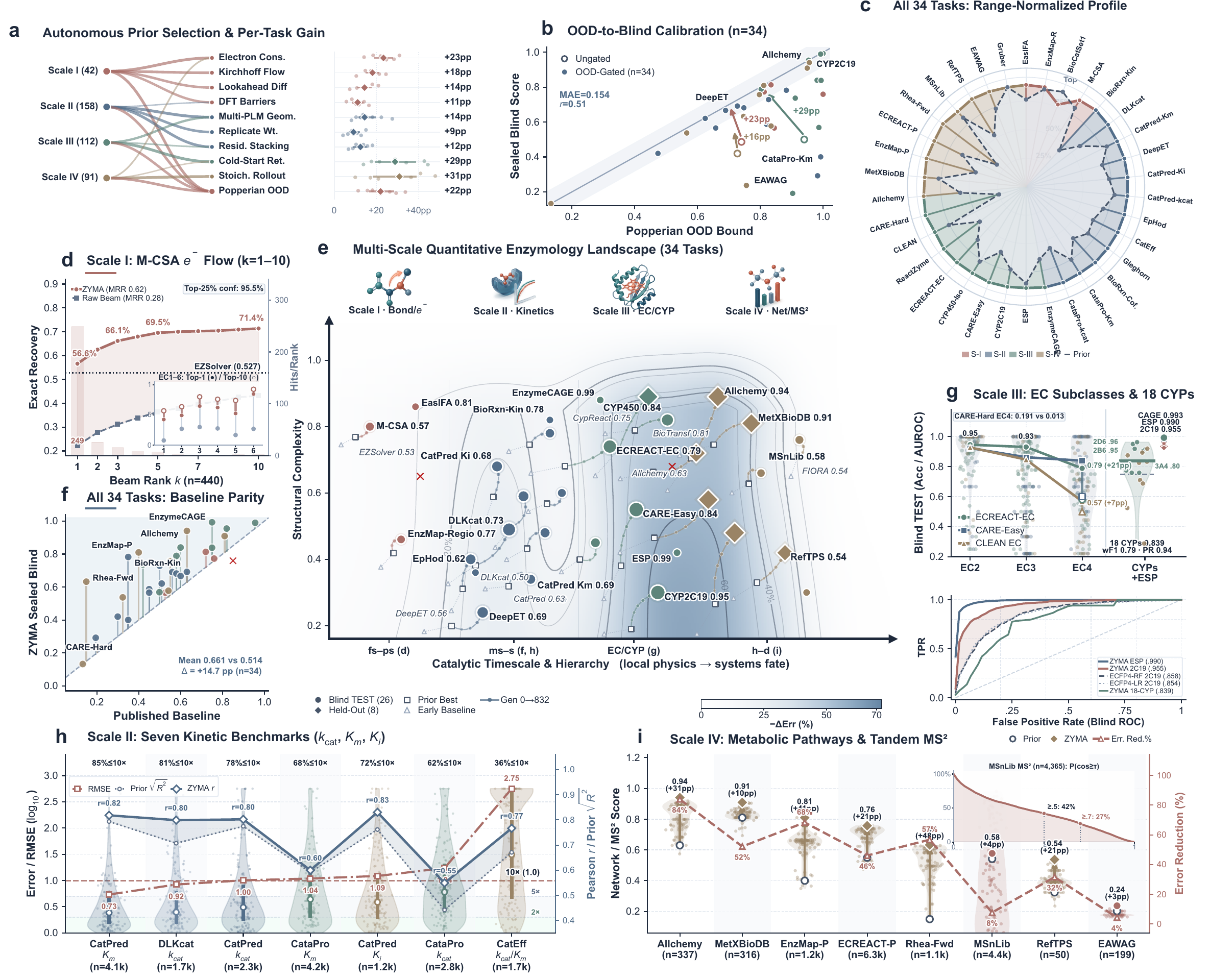}
\caption{\textbf{Multi-scale generalization and mechanistic structure across thirty-four enzymatic benchmarks.} Results cover $832$ generations across $26$ held-out blind-test splits and $8$ frozen author-protocol validation panels (Appendix Table~\ref{tab:reactionworld_sources} and Supplementary Table~S1). \textbf{a}, Alluvial mapping from the four physical scales (Scale~I, $4$; Scale~II, $12$; Scale~III, $9$; Scale~IV, $9$ tasks) to ten selected prior families, with per-cohort held-out gain distributions ($+9$ to $+31\text{ pp}$ mean lift). \textbf{b}, Validation versus OOD scores across all $34$ tasks for rejected candidates (open circles) and OOD-gated ZYMA models (filled circles). \textbf{c}, Range-normalized polar profiles comparing ZYMA (solid line coloured by scale) against published or reference baselines (dashed line) across all $34$ tasks. \textbf{d}, Scale~I M-CSA single-step electron-flow recovery ($n=440$ partial active-site drawings) across beam ranks $k=1\text{--}10$ for ZYMA ($56.6\%$ Top-1, $71.4\%$ Top-10, $\mathrm{MRR}=0.62$; $95.5\%$ Top-1 in the top-confidence quartile), raw beam decoding ($23.2\%$ Top-1, $\mathrm{MRR}=0.296$) and the EZSolver full-mechanism reference ($0.527$); background bars show marginal hits per rank and the inset shows EC1--EC6 recovery. \textbf{e}, Relative error reduction (\%) contours mapped over characteristic reaction timescale ($\mathrm{fs}\text{--}\mathrm{ps}$ to $\mathrm{h}\text{--}\mathrm{d}$) and structural complexity. \textbf{f}, Held-out parity across all $34$ benchmarks ($32$ wins, $1$ tie, $1$ shortfall; two-sided exact sign test $p=7.9\times 10^{-9}$; median relative error reduction $+27.3\%$ across all $34$ tasks, $+30.6\%$ across $32$ wins; $26$ blind-test splits alone $p=1.6\times 10^{-6}$), annotating sequence-only EasIFA ($0.8132$), input-only BioRxn-Cof.\ ($0.4204$) and small-$N$ BioCatSet1. \textbf{g}, Top, Scale~III hierarchical EC2--EC4 accuracy (ECREACT-EC, CARE-Easy, CLEAN and EC3-disjoint CARE-Hard: $0.191$ vs $0.013$) alongside EnzymeCAGE ($0.993$), ESP ($0.990$), CYP2C19 ($0.955$) and 18-CYP. Bottom, blind ROC curves comparing ZYMA against FIT-trained ECFP4-RF ($0.858$) and ECFP4-LR ($0.854$). \textbf{h}, Scale~II $\log_{10}$ error distributions across seven kinetic benchmarks (CatPred $K_m$, $k_{\mathrm{cat}}$, $K_i$; DLKcat; CataPro $K_m$, $k_{\mathrm{cat}}$; CatEff) with $2\times$, $5\times$ and $10\times$ fold-error bands, RMSE curves and Pearson $r$ gains. \textbf{i}, Scale~IV held-out score distributions and relative error reductions across eight metabolic, biodegradation and $\mathrm{MS}^2$ tasks; inset shows the MSnLib ($n=4{,}365$) cosine survival curve $P(\cos \ge \tau)$ ($42\%$ at $\tau=0.5$, $27\%$ at $\tau=0.7$).}
\label{fig:transfer}
\end{figure*}

Enzymatic catalysis spans more than twelve orders of magnitude in space and time, extending from femtosecond bond reorganization inside an active site to hours-long metabolic clearance across cellular and environmental networks. What makes biocatalysis a uniquely demanding testbed for autonomous scientific modeling is that the exact same physical system (an enzyme transforming a chemical substrate) manifests as distinct mathematical objects depending on the scale of observation. At sub-\aa ngstr\"om resolution, reactivity is governed by discrete, conserved electron-flow graphs across a small coordination shell; at millisecond-to-second kinetic timescales, turnover reflects continuous activation free-energy landscapes shaped by both global fold stability and local pocket electrostatics; across evolutionary superfamilies, functional specificity resides on a long-tail sequence--reaction homology manifold; and at systems scales, molecular fate unfolds through open-world stoichiometric cascades and gas-phase ion dissociation. If distinct physical invariants truly govern each regime, an autonomous discovery system operating under strict out-of-distribution (OOD) falsification should not converge onto a single universal predictor. Instead, its converged models should recover a structured correspondence between physical scale, representation geometry and verification constraints. To test this proposition without contaminating held-out evaluation, we executed ZYMA across $832$ autonomous generations behind strictly isolated blind test sets spanning thirty-four benchmarks (Fig.~\ref{fig:framework}a--c). Across all four scales, ZYMA outperformed domain-specific baselines on $32$ of $34$ tasks, achieving a median relative error reduction of $+27.3\%$ ($p=7.9\times 10^{-9}$; Table~\ref{tab:reactionworld_sources} and Fig.~\ref{fig:transfer}a--c,e,f). This advantage remains statistically robust when restricted to the $26$ sealed blind-test splits, clustered into $25$ independent source repositories, audited under matched-horizon comparator controls or evaluated by non-parametric ranks within every individual metric family (Table~\ref{tab:reactionworld_sources}, Extended Data Fig.~4g and Supplementary Table~S7). More consequential than aggregate benchmark superiority, however, is the analytical structure exposed by the thirty-four-benchmark atlas: autonomous falsification reveals why physical admissibility must precede statistical aggregation, exposes an inherent tension between evolutionary pretraining priors and gain-of-function enzyme engineering, and delineates precisely where representation alignment versus missing physical observables governs generalization.

At the molecular and kinetic scales (Scales~I and~II), autonomous search exposed two complementary structural phenomena that clarify where statistical learning succeeds and where it fails without explicit physical or experimental grounding. At Scale~I, elementary catalytic steps from the Mechanism and Catalytic Site Atlas (M-CSA, $n=440$ held-out partial active-site drawings) reveal a systematic failure of unconstrained statistical consensus: applying Minimum Bayes Risk (MBR) aggregation directly to raw beam-decoded electron paths actively degraded blind Top-1 accuracy from $23.2\%$ to $21.8\%$. This reversal arises from a structural property of discrete chemical generation rather than sampling noise. Autoregressive decoders over reaction graphs do not commit independent, zero-mean errors that cancel under majority voting; instead, they concentrate probability mass onto syntactically frequent yet valence-violating truncation motifs, so naive statistical consensus amplifies chemically inadmissible modes. Enforcing zero-parameter Kirchhoff relay-atom electron neutrality prior to electronic-descriptor reranking resolved this pathology not merely by supplying an additional tabular feature, but by restricting the support of the candidate distribution to the physically valid electron-flow manifold. Within this conserved manifold, consensus reranking more than doubled exact single-step Top-1 recovery to $56.6\%$ and Top-10 recovery to $71.4\%$ across all six enzyme classes, reaching $95.5\%$ Top-1 precision in the highest-confidence quartile (Fig.~\ref{fig:transfer}d). Ablating Kirchhoff conservation and conservation-derived candidates from the complete pipeline reduced blind Top-1 to $50.2\%$, below EZSolver's $52.7\%$ full-mechanism literature reference ($p=4.6\times 10^{-7}$; Supplementary Table~S25, Panel~A, and Supplementary Fig.~S5e). Pairing electronic descriptors with reaction-center topology analogously improved regioselectivity on EnzymeMap. At Scale~II, where optimal physicochemical conditions ($\mathrm{pH}_{\mathrm{opt}}$, $T_{\mathrm{opt}}$) and steady-state turnover ($k_{\mathrm{cat}}$) couple global protein-folding thermodynamics and conformational dynamics with local active-site electrostatics, combining complementary whole-protein language models (ProtT5 and ESM-2) with pocket-aware nonlinear residual ensembles outperformed specialist baselines across all eleven continuous benchmarks (Fig.~\ref{fig:transfer}c,f,h and Table~\ref{tab:reactionworld_sources}). This accuracy does not stem from memorizing familiar enzyme--substrate pairs: a four-quadrant generalization audit across $n=9{,}330$ kinetic measurements confirms positive predictive correlation even when both enzyme and substrate are unseen ($r=0.453\text{--}0.682$; Extended Data Fig.~4k and Supplementary Table~S19). Yet sign-stratified auditing across $951$ low-homology ($<40\%$ sequence identity) wild-type-to-mutant pairs uncovered an asymmetric trade-off of evolutionary pretraining. Although ZYMA substantially lowered overall turnover error relative to official CataPro ($\mathrm{MAE}=0.755$ versus $0.842$), its sequence-derived representations inherited a pervasive purifying-selection prior that predicted activity loss for $96.5\%$ of all mutants, achieving $96.2\%$ sensitivity on deleterious substitutions ($\Delta\log_{10} k_{\mathrm{cat}}<-0.25$) but only $1.2\%$ on rare beneficial gain-of-function mutations ($>+0.25$; Extended Data Fig.~4i and Supplementary Table~S19). Because natural protein sequence corpora are overwhelmingly sculpted by stabilizing selection against destabilizing mutations, minimizing average kinetic error on natural-mutation benchmarks does not automatically yield a reliable oracle for directed-evolution design---exposing a fundamental tension between evolutionary priors and functional enhancement that parallels the elevated residual error observed in extremophile $\mathrm{pH}_{\mathrm{opt}}$ regimes despite tight overall calibration ($\mathrm{MAE}=0.48\text{ pH}$; Extended Data Fig.~4b).

At evolutionary scales (Scale~III), autonomous search diagnosed representation-norm distortion as a central geometric bottleneck separating densely sampled enzyme families from rare lineages and closely related paralogs. Biochemical function databases are severely imbalanced across Enzyme Commission (EC) hierarchies: abundant catalytic classes accumulate thousands of annotated sequences, whereas rare sub-subclasses and specialized human cytochrome P450 (CYP) isoforms---which share a highly conserved haem-containing fold while diverging at a small subset of pocket-lining specificity determinants---are comparatively sparse. Under standard Euclidean linear classification, this sampling imbalance is absorbed directly into the vector magnitude (norm) of learned class weights and prototypes; consequently, under distribution shift toward under-represented families or paralogous isoforms, norm inflation overwhelms subtle directional chemical signals and biases predictions toward high-frequency classes. Projecting both enzyme and reaction representations onto the unit hypersphere through L2 normalization and matching each query against multiple evolutionary homologs via cosine similarity removed norm-induced confounding, constraining discrimination to pure angular alignment (Fig.~\ref{fig:transfer}g). Within observed enzyme lineages, this norm-invariant geometry approached ceiling accuracy on substrate specificity (ESP) and human CYP selectivity (CYP2C19 and the 18-isoform panel), while consistently reducing hierarchical EC prediction errors across ECREACT-EC, CARE-Easy, ReactZyme and CLEAN (Supplementary Table~S1). Its diagnostic power is sharpest on the EC3-disjoint open-set benchmark CARE-Hard, in which held-out reactions belong to three-digit catalytic sub-subclasses entirely absent from training: replacing Euclidean prototypes with multi-homolog cosine retrieval lifted four-digit EC4 accuracy $14.7$-fold over official CREEP ($0.191$ versus $0.013$). Yet the persistence of an accuracy plateau near $19\%$ is equally informative, as it defines the intrinsic limit of sequence-based evolutionary geometry. Angular alignment over evolutionary manifolds supports smooth interpolation across neighbouring catalytic families that share conserved mechanistic motifs, but cannot infer transition-state stabilization for unseen bond-making chemistries without explicit three-dimensional active-site geometry and quantum-chemical energetic priors.

At systems scale (Scale~IV), autonomous evolution demonstrated that adjacency within an experimental workflow does not imply representational compatibility (Fig.~\ref{fig:transfer}i). Although metabolic-fate prediction and tandem mass-spectrometric ($\mathrm{MS}^2$) annotation are routinely paired in metabolomics and environmental suspect screening, unconstrained neural generators fail across these two regimes for distinct physical reasons. In solution-phase metabolic and biodegradation cascades, sequential enzymatic transformations operate inside an open biological milieu in which omitted cofactors, solvent species or Phase-II conjugation donors readily disrupt atom accounting. Without explicit stoichiometric invariants, even isolated single-step mass discrepancies compound exponentially across multistep rollouts and generate chemically impossible reaction branches. Restricting pathway expansion to mass-conserving transformations enforced chemically admissible multistep trajectories across human metabolism (MetXBioDB), microbial and environmental biodegradation (EAWAG-BBD, RefTPS) and prebiotic networks (Allchemy). Gas-phase tandem mass spectrometry, by contrast, interrogates unimolecular, collision-energy-driven ion dissociation in vacuum rather than bimolecular enzymatic catalysis in solution. Because collision-induced dissociation channels disproportionate ion current into a few intense neutral-loss peaks, unweighted Euclidean losses prioritize abundant uninformative ions while obscuring the weaker backbone fragments that distinguish constitutional isomers. Rather than forcing gas-phase fragmentation into solution-phase arrow-pushing syntax or unweighted spectral objectives, ZYMA selected and refined a task-native fragmentation predictor evaluated in variance-stabilized square-root intensity ($\sqrt{I}$) cosine space, lifting sealed author-split MSnLib accuracy from $0.542$ (FIORA) to $0.578$ (Fig.~\ref{fig:transfer}i and Table~\ref{tab:reactionworld_sources}). This internal bifurcation within Scale~IV articulates a general modeling principle: distinct scientific tasks should share an inductive bias only when they share underlying physical conservation laws and measurement-noise geometry, rather than merely occupying consecutive stages of an analytical pipeline.

Finally, contrasting two autonomous rescues against the two remaining non-winning benchmarks establishes a sharp operational boundary between \textit{representation-limited} and \textit{information-limited} regimes while offering a broader lesson for scientific foundation models (Fig.~\ref{fig:transfer}b,f). Where predictive bottlenecks arose from silent data-alignment or representation-hygiene defects rather than missing physical observables, autonomous failure diagnosis unlocked substantial blind-test advances. On EasIFA active-site annotation \citep{wang2024easifa}, ZYMA detected and corrected a one-residue sequence-indexing offset and coupled protein-language embeddings with sequence-predicted structural-alphabet (3Di) homolog retrieval---capturing local three-dimensional pocket geometry directly from sequence without crystal coordinates---lifting strictly sequence-only blind F1 from $0.6627$ to $0.8132$ and surpassing the 3D-structure specialist baseline ($0.7200$). Analogously, on publication-grouped BioRxn-Cofactor, eliminating auxiliary database text artifacts through strictly input-only embedding-bag retrieval elevated blind micro-F1 from $0.2382$ to $0.4204$ (versus $0.3000$ baseline). By contrast, ZYMA's sole evolved shortfall occurred on BioCatSet1 \citep{narayan2025biocatset} ($0.7594$ versus $0.8500$), an orphan non-haem iron superfamily represented by only $n=102$ training reactions---where an autonomous candidate exploiting a target-leaking metadata column was audited and quarantined rather than promoted---and its single tie occurred on zero-shot Gruber ($0.133$), which shifts onto an uncalibrated wet-lab assay scale. Interpreted alongside OOD calibration and group-leakage audits (Extended Data Fig.~2, Supplementary Fig.~S4 and Supplementary Note~12), the thirty-four-benchmark atlas directly challenges the assumption that scaling a single monolithic foundation architecture will automatically unify complex empirical sciences. Even when initialized from identical pretrained protein and chemical backbones, falsification-driven search converged onto mutually incompatible inductive biases across scales: whole-protein pooling that stabilizes Scale~II thermodynamics actively dilutes Scale~I atomic electron conservation, and evolutionary cosine alignment that resolves Scale~III families fails on Scale~IV gas-phase spectra unless transformed into variance-stabilized intensity space (Supplementary Table~S20). Predictive generalization across living chemistry therefore depends not on backbone parameter scale in isolation, but on co-adapting representation geometry, physical admissibility constraints and falsification protocols to the governing invariants of each empirical regime.

\subsection*{Separating generalization from memorization in noisy biocatalysis}

\begin{figure*}[p]
\centering
\includegraphics[width=\textwidth,height=0.76\textheight,keepaspectratio]{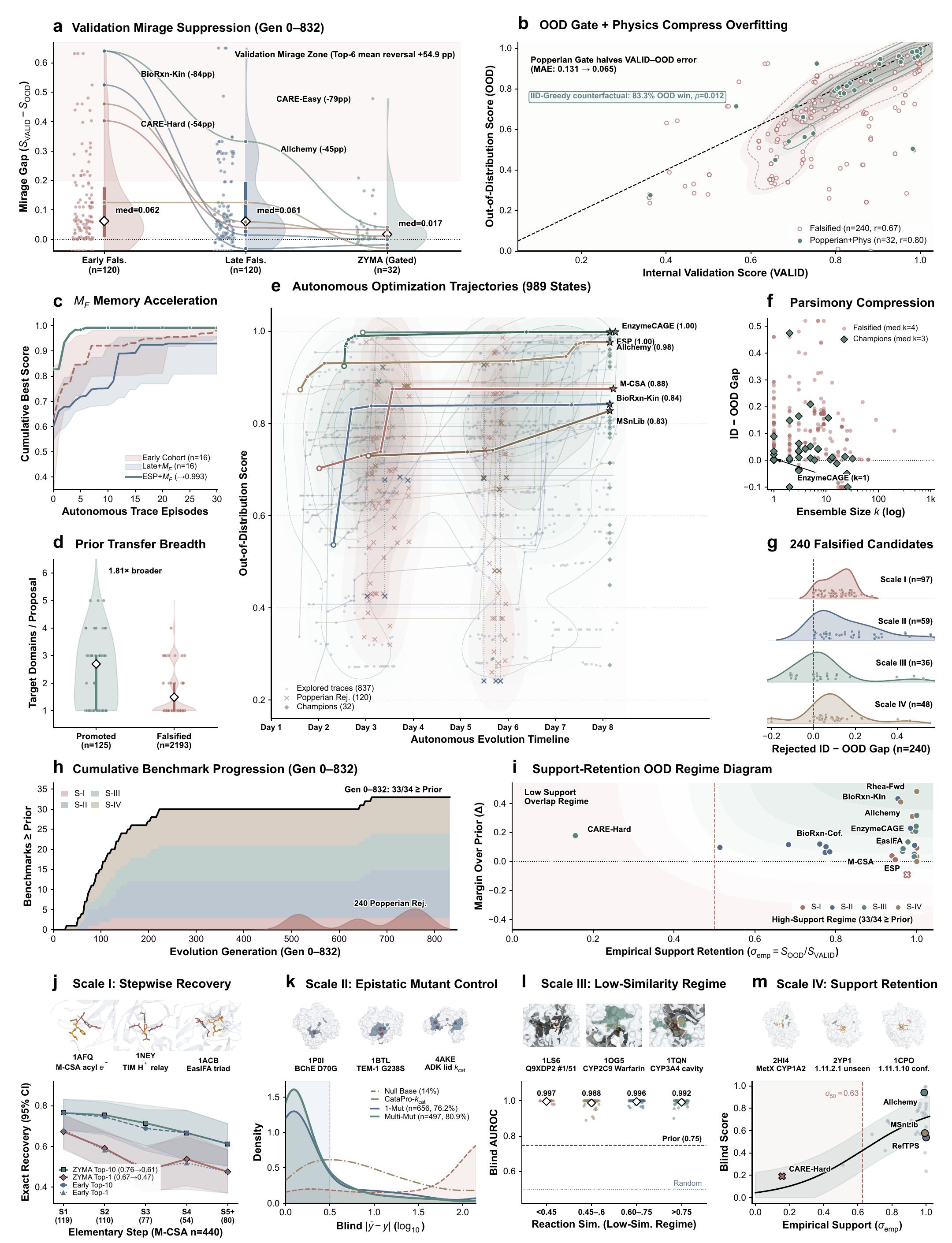}
\caption{\textbf{Separating generalization from memorization via out-of-distribution falsification and shortcut controls.} \textbf{a}, Validation-to-OOD gap ($S_{\mathrm{VALID}} - S_{\mathrm{OOD}}$) for early rejections ($n=120$, median $0.062$), late rejections ($n=120$, median $0.061$) and OOD-gated ZYMA models ($n=32$, median $0.017$; top-6 task reversal $+54.9\text{ pp}$). \textbf{b}, Internal VALID versus OOD parity for rejected runs ($n=240$, $r=0.67$, $\mathrm{MAE}=0.131$) and gated ZYMA models ($n=32$, $r=0.80$, $\mathrm{MAE}=0.065$); counterfactual offline replay against an IID-greedy policy yields an $83.3\%$ non-tied OOD win rate (two-sided paired Wilcoxon $p=0.012$). \textbf{c}, Workspace convergence comparing $16$ early-cohort and $16$ late-cohort workspaces under negative memory ($\mathcal{M}_F$), alongside the ESP internal VALID trajectory ($0.993$). \textbf{d}, Cross-domain transfer breadth across $2{,}318$ proposals for promoted hypotheses ($n=125$, mean $2.70$ domains) versus rejected candidates ($n=2{,}193$, mean $1.49$ domains; $1.81\times$). \textbf{e}, Timestamped evolution trajectories across $989$ states within the main eight-day window ($837$ explored, $120$ rejected, $32$ promoted), with six highlighted cross-scale trajectories and rejection-pivot stems. \textbf{f}, Ensemble size versus ID--OOD gap for promoted models (median $k=3$; EnzymeCAGE $k=1$) and rejected candidates (median $k=4$). \textbf{g}, Rejected ID--OOD gap distributions stratified across Scales~I--IV ($n=240$). \textbf{h}, Cumulative discovery counts across $832$ generations alongside $240$ archived rejections ($26$ blind-test splits and $8$ validation panels). \textbf{i}, Blind margin over prior baselines versus support retention ($\sigma_{\mathrm{emp}} = S_{\mathrm{OOD}}/S_{\mathrm{VALID}}$). \textbf{j}, Scale~I M-CSA recovery stratified by step depth ($n=440$, S1--S5+; $95\%$ Wilson CI): Top-10 ($76.5\%\to 61.3\%$) and Top-1 ($67.2\%\to 47.5\%$; PDB 1AFQ, 1NEY, 1ACB). \textbf{k}, Scale~II blind $|\hat{y}-y|$ ($\log_{10}$) error densities for single mutants ($76.2\%$ within $0.5\text{ log}_{10}$, $n=656$) and multi-mutants ($80.9\%$, $n=497$) versus a global-mean null ($14\%$; PDB 1P0I, 1BTL, 4AKE). \textbf{l}, Scale~III double-OOD specificity AUROC across low-similarity bins on EnzymeCAGE ($0.997$, $0.988$, $0.996$, $0.992$ vs $0.75$ baseline) and the symmetric ESP double-OOD corner ($<40\%$ identity $\times <0.45$ Tanimoto, $\mathrm{AUROC}=0.889$; PDB 1LS6, 1OG5, 1TQN). \textbf{m}, Empirical logistic support-retention curve ($\sigma_{50} \approx 0.63$) comparing CARE-Hard (Scale~III) against Scale~IV tasks (RefTPS, MSnLib, Allchemy and MetXBioDB; PDB 2HI4, 2YP1, 1CPO).}
\label{fig:popperian}
\end{figure*}

In formal domains such as theorem proving or algorithm optimization, deterministic verifiers guarantee that every higher score represents an objective advance. In empirical biochemistry, by contrast, any held-out validation cohort is merely a finite-sample, noisy proxy for physical truth. When an autonomous agent iterates against a fixed in-distribution (IID) validation split over hundreds of generations, it encounters a structural failure mode qualitatively distinct from classical single-pass overfitting. Whereas conventional model selection evaluates a fixed set of hypotheses once against held-out data, closed-loop autonomous discovery continuously reshapes its own hypothesis class---modifying feature representations, physical invariances, model families and ensemble structure in response to cumulative validation feedback. Over long horizons, this adaptive feedback erodes statistical independence between the search trajectory and the validation cohort, triggering a selection reversal: rather than uncovering generalizable chemical mechanisms, the agent reverse-engineers the finite curation history of the validation split---shared molecular scaffolds, homologous sequence clusters and laboratory-specific assay conventions---converting sampling fluctuations into illusory optimization gradients that inflate internal scores while eroding generalization to unseen chemistry. Tracking ZYMA across $832$ autonomous generations exposes a sharp divergence governed by validation protocol and physical grounding (Fig.~\ref{fig:popperian}a,b). Across $240$ archived rejections evaluated without out-of-distribution (OOD) gating, validation performance consistently diverges from true OOD accuracy (median gap $0.062$ early and $0.061$ late; Extended Data Fig.~1l and Extended Data Fig.~2d); coupling adversarial structural stress tests ($\pi_P \leftrightarrow \pi_F$ across Murcko scaffolds, $<40\%$ sequence identity, EC3-disjoint families and publication-DOI groups) with physical conservation checks compresses the median discrepancy nearly fourfold to $0.017$ and halves validation-to-OOD error ($\mathrm{MAE}=0.065$ versus $0.131$). Because comparing promoted against rejected candidates solely along the gating axis risks selection circularity, we performed a non-tautological \textit{counterfactual offline replay} across the entire uncapped archive of $1{,}161$ candidate evaluations spanning $32$ paired workspaces (Supplementary Fig.~S1 and Table~S18). On half of all tasks ($16/32$), an ungated candidate transiently or terminally topped internal IID validation prior to OOD gating, showing that a conventional IID-greedy strategy would be diverted onto brittle, dataset-specific solutions across $12$ non-tied terminal OOD outcomes. Replaying OOD-gated ZYMA against that IID-greedy policy on the identical candidate archive yields an $83.3\%$ non-tied OOD win rate ($10$ wins, $2$ losses and $20$ ties; two-sided paired Wilcoxon $p=0.0122$), directly establishing that falsification-based selection outperforms greedy validation optimization conditional on a shared discovery trajectory (complete replay ledger and controlled seven-system comparison in Supplementary Figs.~S1a--c and~S6a--h and Tables~S18 and~S26).

Intuition suggests that imposing a stringent falsification barrier on an autonomous scientist should impede exploration by prematurely discarding high-scoring leads. ZYMA's long-horizon archive reveals the opposite: systematic refutation acts as a primary engine of generalizable discovery (Fig.~\ref{fig:popperian}c--f). In experimental science, institutional memory is disproportionately built from failed controls and excluded artefacts---knowing which spurious signals mimic genuine phenomena saves years of unproductive inquiry. ZYMA's negative falsification memory ($\mathcal{M}_F$) formalizes this exact epistemic role: refuted hypotheses and shortcuts are not discarded as sunk cost, but instead carve out an evolving inductive boundary that steers subsequent workspaces away from recurring statistical traps and toward physically transferable representations, accelerating OOD convergence in later cohorts relative to earlier ones (Fig.~\ref{fig:popperian}c). Across $2{,}318$ scored transfer proposals, promoted physical hypotheses generalize across $1.81\times$ more target domains per proposal than falsified single-domain shortcuts (Fig.~\ref{fig:popperian}d). In addition, ZYMA's transfer calibration ledger reduces its own cross-domain intervention prediction error more than sevenfold across $2{,}200$ calibrated nodes ($\mathrm{MAE}=0.291$ to $0.040$; Extended Data Fig.~5d), indicating that the system progresses beyond blind trial-and-error to acquire a calibrated internal model of which physical priors transfer positively across scales and which induce negative interference. In parallel, parsimony constraints prune unsubstantiated model capacity along the search trajectory, guiding evolution toward compact champions (median ensemble size $k=3$ versus $k=4$ among falsified candidates, collapsing to a single model $k=1$ on EnzymeCAGE; Fig.~\ref{fig:popperian}e,f and Supplementary Fig.~S6g) while allowing roughly one quarter ($25.66\%$) of main-campaign episodes to resolve through lightweight analytical diagnosis without full retraining as $\pi_F$ intercepts one-third ($33.33\%$) of candidate promotions (Supplementary Fig.~S1d--g and Algorithm~S1). Scientific maturity in autonomous modeling thus manifests not in accumulating ever-larger model stacks, but in learning precisely which paths are doomed to fail.

Dissecting ZYMA's falsification archive and test-time reasoning behaviour exposes two deeper methodological principles with direct consequences for autonomous scientific agents. The first concerns the operational boundary of multi-agent verbal deliberation. Many contemporary AI-scientist frameworks assume that multi-turn free-text reflection and debate universally improve scientific reasoning. Controlled routing ablations across $790$ validation runs demonstrate the contrary: on continuous enzyme-kinetic regression, unconstrained free-text debate actively degrades predictive accuracy ($-1.67\text{ pp}$; Extended Data Fig.~5b). The root cause is structural: natural language lacks an intrinsic metric geometry for continuous physical scalars, so in the absence of an exact symbolic arbiter, iterative verbal debate performs an unanchored walk in scalar space that amplifies uncalibrated numerical variance. Only when symbolic counterfactual refutation is restricted strictly to discrete mechanistic conflicts---where formal valence and stoichiometry laws provide an unambiguous physical referee---while continuous quantities are routed to physically bounded $\log_{10}$-median aggregation does the system achieve a $+3.26\text{ pp}$ net turnaround ($+1.59\text{ pp}$ over baseline). The second principle emerges from stratifying all $240$ archived falsifier rejections across physical scales (Fig.~\ref{fig:popperian}g,h; Extended Data Fig.~1i--l and Extended Data Fig.~2d,f). Models at different scales do not fail in the same way under distribution shift: at Scales~II and~III, high-dimensional continuous predictors possess ample statistical capacity to absorb training correlations without violating hard syntax, and therefore fail predominantly through \textit{statistical memorization} of sequence homology or assay clusters; at Scales~I and~IV, by contrast, discrete electron-flow and multistep reaction graphs reside on a narrow chemically valid manifold where minor errors invalidate the entire molecular state, so rejections predominantly expose \textit{physical-law violations} such as broken valence conservation or stoichiometric drift. Neither statistical regularization alone nor hard-coded physical rules alone can therefore govern multi-scale biochemistry; generalizable autonomous discovery requires dual-layer falsification matched to each regime.

Passing split-level OOD gating is necessary but not sufficient to establish genuine mechanistic generalization. Even under strict train--test isolation, biochemical models can achieve deceptively strong aggregate scores by exploiting domain-specific shortcuts that standard split audits overlook: matching stereotyped opening templates in multistep reaction cascades, anchoring on wild-type catalytic baselines in mutagenesis datasets, or relying on one-sided nearest-neighbour similarity in enzyme--substrate pairing. To separate true chemical and evolutionary generalization from these subtler artefacts, we subjected the frozen ZYMA champions to three targeted stress controls (Fig.~\ref{fig:popperian}j--l). At Scale~I, opening steps in enzymatic pathways (such as initial deprotonation or nucleophilic attack on common functional groups) are highly stereotyped, whereas deeper intermediates (S3--S5+) involve strained, transient species rarely encountered in isolation; stratifying held-out M-CSA pathways ($n=440$) by elementary step depth confirms that frozen ZYMA sustains high exact Top-10 ($76.5\%$ to $61.3\%$) and Top-1 ($67.2\%$ to $47.5\%$) recovery deep into multistep cascades, reflecting coherent tracking of evolving electronic states rather than initial-step template lookup (Fig.~\ref{fig:popperian}j). At Scale~II, because many single-point mutations only modestly perturb wild-type turnover, a predictor can score well merely by memorizing wild-type scaffolds; evaluating coupled multi-mutant perturbations ($n=497$) alongside single-point variants ($n=656$) shows that ZYMA places $80.9\%$ of multi-mutants and $76.2\%$ of single mutants within $0.5\text{ log}_{10}$ units of experimental turnover versus $14\%$ for a global-mean null baseline, ruling out trivial wild-type anchoring while noting that explicit non-additive epistasis relative to an additive single-mutant sum remains to be systematically benchmarked (Fig.~\ref{fig:popperian}k). At Scale~III, one-sided OOD splits still permit nearest-neighbour retrieval along the familiar modality; two-dimensional double-OOD audits simultaneously depress enzyme sequence identity and substrate chemical similarity to eliminate this shortcut (Fig.~\ref{fig:popperian}l). On the strictly symmetric within-enzyme ESP benchmark, ZYMA retains $\mathrm{AUROC}=0.977$ below $40\%$ sequence identity, maintains $\mathrm{AUROC}=0.889$ ($\mathrm{AUPRC}=0.902$) in the strict double-OOD corner ($<40\%$ identity and $<0.45$ substrate Tanimoto similarity), and reaches $\mathrm{AUROC}=0.997$ against high-homology ($\ge 70\%$) hard negatives that share nearly identical folds while rejecting the wrong substrate---confirming genuine cross-modal recognition; on EnzymeCAGE, accuracy similarly holds across low-similarity twilight bins ($\mathrm{AUROC}=0.997$ versus $0.75$ baseline, noting transparently that EnzymeCAGE's official negative pool samples seen sequences from similar reactions, rendering ESP the stricter symmetric control).

One of the hardest open questions in autonomous scientific modeling is determining before large compute investments whether poor performance reflects an inductive-bias bottleneck amenable to further search or a physical observability bottleneck requiring new experimental measurements. Projecting all thirty-four heterogeneous benchmarks onto empirical support retention ($\sigma_{\mathrm{emp}} = S_{\mathrm{OOD}}/S_{\mathrm{VALID}}$, measuring the fraction of validation performance preserved under structural distribution shift) organizes disparate outcomes into a coherent diagnostic lens on solvability (Fig.~\ref{fig:popperian}i,m; Extended Data Fig.~2e). An exploratory logistic fit yields an empirical separation heuristic near $\sigma_{50} \approx 0.63$ that visually distinguishes well-supported metabolic, kinetic, specificity and $\mathrm{MS}^2$ regimes from low-support open-set observability barriers such as CARE-Hard. Because the negative-class sample is small and native metric floors vary across AUROC, $R^2$ and F1, we treat $\sigma_{50}$ not as a universal physical law, but as a practical diagnostic criterion: where training observables already span the governing physical degrees of freedom, falsification-driven evolution reliably distills generalizable predictors from noisy data; where essential structural or mechanistic observables are absent, autonomous iteration reaches a principled stop and points directly toward the experimental inputs required next. Together, counterfactual replay on a shared archive, negative-memory and verbal-reasoning boundaries, scale-resolved shortcut controls and support-retention diagnostics establish falsifiable computational boundaries for autonomous modeling while remaining clearly distinct from prospective wet-lab validation.

\subsection*{Mechanistic representations recover active pockets and calibrate uncertainty}

\begin{figure*}[p]
\centering
\includegraphics[width=\textwidth,height=0.745\textheight,keepaspectratio]{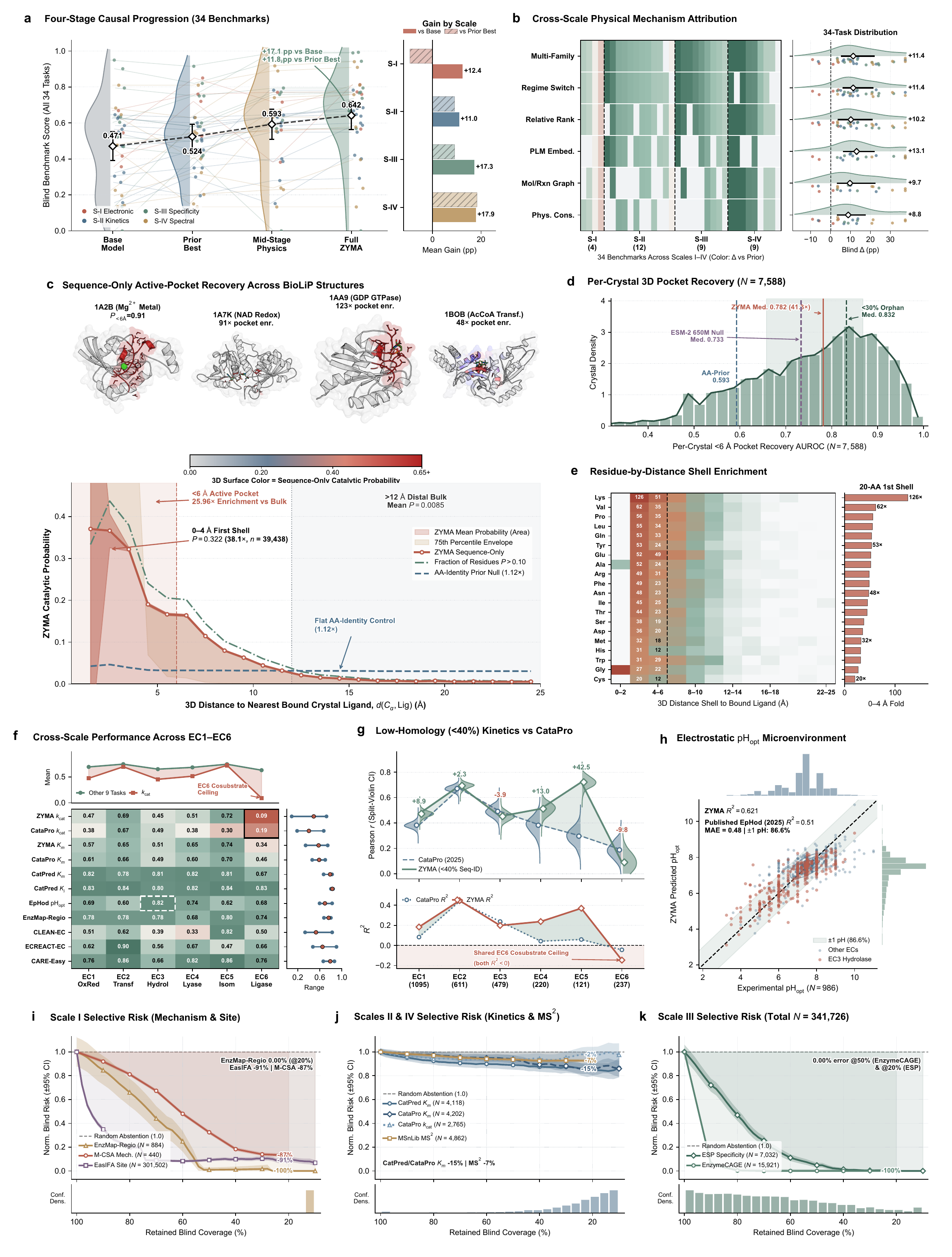}
\caption{\textbf{Mechanistic representations recover active pockets without 3D inputs, delineate observability boundaries and calibrate uncertainty.} \textbf{a}, Four-stage retrospective ablation across all $34$ benchmarks from Base Model and Prior Best through Mid-Stage Physics to Full ZYMA ($32/34$ wins, $33/34 \ge$ prior, median relative error reduction $+27.3\%$; Friedman--Nemenyi $p=7.2\times 10^{-16}$). \textbf{b}, Task-by-mechanism attribution matrix ($34$ tasks $\times$ $6$ mechanism families, $204$ cells) coloured by held-out gain over Prior Best, with raincloud summaries. \textbf{c}, Sequence-only (zero-3D) active-pocket localization across $7{,}964$ BioLiP X-ray crystals ($2{,}829{,}047$ residues): top, representative structures (1A2B, 1A7K, 1AA9, 1BOB) coloured by residue catalytic probability; bottom, radial probability profile versus ligand distance $d(C_\alpha,\mathrm{Lig})$ showing $38.1\times$ enrichment in the $0\text{--}4\text{ \AA}$ shell ($P=0.322$, $n=39{,}438$) and $25.96\times$ within $<6\text{ \AA}$ relative to $>12\text{ \AA}$ bulk ($P=0.0085$), versus an amino-acid-identity prior ($1.12\times$). \textbf{d}, Per-crystal $<6\text{ \AA}$ pocket-recovery AUROC distribution ($N=7{,}588$ valid crystals): ZYMA median $\mathrm{AUROC}=0.782$ overall and $0.832$ on $<30\%$ orphan enzymes (median enrichment $41.3\times$), versus a frozen ESM-2 650M conservation null (median $0.733$, mean $0.714$, Wilcoxon $p=6.0\times 10^{-30}$) and the amino-acid prior ($0.593$; Supplementary Fig.~S3 and Tables~S13 and~S24). \textbf{e}, Twenty-amino-acid by $12$-shell fold-enrichment matrix ($240$ cells, $2.83\text{M}$ residues) and $0\text{--}4\text{ \AA}$ first-shell bars (Lys $126\times$ to Cys $20\times$), including $52\text{--}62\times$ enrichment on hydrophobic pocket-wall residues (Val, Pro, Leu, Ala). \textbf{f}, Enzyme Commission (EC1--EC6) performance heatmap across $11$ tasks ($66$ cells) with per-task range summaries. \textbf{g}, Unseen $<40\%$ sequence-identity $k_{\mathrm{cat}}$ regression versus official CataPro across EC1--EC6 ($n=1{,}095, 611, 479, 220, 121, 237$): split violins show Pearson $r$ and bottom curves show $R^2$ (both models fall below $R^2=0$ on EC6 ligases). \textbf{h}, Optimal-pH ($\mathrm{pH}_{\mathrm{opt}}$) blind parity scatter on locked EpHod ($N=986$; ZYMA $R^2=0.621$, $\mathrm{MAE}=0.48\text{ pH}$, $86.6\%$ within $\pm 1\text{ pH}$ vs published EpHod $R^2=0.51$). \textbf{i--k}, Selective-prediction risk--coverage curves ($2\%$ steps, $\pm 95\%$ CI, with confidence-density histograms; $N=341{,}726$ blind predictions across nine tasks) for Scale~I electronic/site tasks (\textbf{i}: EnzMap-Regio $-100\%$ risk at $20\%$ coverage, EasIFA Site $-91\%$, M-CSA $-87\%$), Scale~II kinetics and Scale~IV $\mathrm{MS}^2$ (\textbf{j}: $K_m$ $-15\%$, $\mathrm{MS}^2$ $-7\%$, $k_{\mathrm{cat}}$ $-2\%$) and Scale~III specificity (\textbf{k}: EnzymeCAGE $0.00\%$ error at $50\%$ coverage, ESP $0.00\%$ error at $20\%$ coverage).}
\label{fig:mechanistic}
\end{figure*}

A stringent test of whether a predictive system has internalized genuine physical mechanisms, rather than statistical interpolation from parameter scaling, is not its in-distribution accuracy but whether its relative advantage erodes or widens as chemical structures and protein sequences depart from the training distribution~\citep{vantilborg2026edge}. A four-stage retrospective ablation spanning $1{,}065$ development traces across all thirty-four benchmarks confirms that Full ZYMA (Friedman--Nemenyi average rank $1.13$) consistently outperforms both Mid-Stage Physics ($2.19$) and Published Prior baselines ($3.21$; $p=7.2\times 10^{-16}$, $+10.6\text{ pp}$ pooled gain; Fig.~\ref{fig:mechanistic}a; Extended Data Fig.~2b, Extended Data Fig.~4g,j and Supplementary Figs.~S4c and~S6b). This margin expands under severe distribution shift: on CYP2C19 inhibition ($n=2{,}533$), ZYMA's lead over seven training-split-matched baselines widens to $+15.8\text{ pp}$ in far-OOD chemical space ($\text{Tanimoto}<0.35$) and $+11.6\text{ pp}$ on unseen molecular scaffolds ($0.945$ versus $0.830$); on $<40\%$ sequence-identity kinetics ($n=2{,}765$), ZYMA compresses long-tail error ($p=3.6\times 10^{-10}$), outperforms official CataPro~\citep{wang2025catapro} across $8$ of $10$ statistically significant catalytic subfamilies, and reduces overall wild-type-to-mutant turnover error ($\mathrm{MAE}=0.755$ versus $0.842$, $n=951$) while exposing the purifying-selection deleterious prior that limits gain-of-function variants (Extended Data Fig.~4a--k). Inspecting the $204$-cell attribution matrix spanning $34$ tasks and $6$ mechanism families (Fig.~\ref{fig:mechanistic}b) reveals that these gains do not arise from uniform black-box ensembling, but instead exhibit sharp scale-locked block structure: conservation-grounded reaction graphs govern Scales~I and~IV, whereas whole-protein representation manifolds---whose $1{,}536$-dimensional space spontaneously partitions $6{,}596$ enzymes into six turnover-ordered functional clusters without kinetic supervision ($\mathrm{Silhouette}=0.40$, Kruskal--Wallis $H=226$; Extended Data Fig.~2a)---and L2-normalized geometric matching govern Scales~II and~III. This one-to-one decoupling between physical scales and mechanism families provides quantitative evidence that ZYMA captures intrinsic mechanistic structure.

The cross-reaction robustness observed at Scales~I and~IV is anchored in a mass- and charge-conserving electron-flow representation~\citep{joung2025flower}, which recasts chemical transformation from brittle string translation into conservation-constrained bond rearrangement. Independent chemical benchmarks directly verify this physical grounding (Extended Data Fig.~5i; Supplementary Tables~S8 and~S16). Across $5{,}752$ atom-balanced elementary bond-rearrangement steps, enforcing exact mass and charge conservation achieves $97.2\%$ Top-1 chemical legality and lifts recall from $78.5\%$ (Top-1) to $96.7\%$ (Top-5) and $99.4\%$ (Top-32). Derived-inverse disconnections outperform forward steps by $+7.3\text{ pp}$ ($82.2\%$ versus $74.9\%$). Rather than a modelling deficiency, this asymmetry quantifies isolated forward selectivity degeneracy: absent the stereoelectronic constraints of an enzyme active pocket, a single reactant often admits multiple thermodynamically viable bond-cleavage pathways, whereas reverse reconstruction naturally collapses this branching. On the $7{,}924$-reaction, $50$-class Schneider classification probe, the frozen electron-flow encoder achieves $0.9040$ Macro-F1 using only $10\%$ of training labels---matching fully supervised RXNFP ($0.9043$)~\citep{schwaller2021rxnfp} and surpassing fully supervised DRFP ($0.8946$)~\citep{probst2022drfp} for a $10$-fold gain in label efficiency---before reaching $0.9687$ under full supervision (ceding a narrow margin to RXNFP only at the extreme $1\%$ few-shot boundary, $0.7405$ versus $0.6889$). When extrapolated to open-world environmental biotransformation networks with severely incomplete cofactors (RefTPS~\citep{mayahi2026fairtps}), closed-world graph execution alone is bounded by unrecorded water, dioxygen or coenzyme partners; explicitly decoupling source-audited co-reactant hypotheses from conserved executed-graph evidence elevates micro-F1 by $+29.9\text{ pp}$ ($0.2387$ to $0.5374$), alongside consistent gains across biocatalytic and strict author-version environmental benchmarks~\citep{hafner2024envipath} (after auditing and quarantining an inflated $0.9352$ union-set wrapper artefact; Table~\ref{tab:reactionworld_sources}, Supplementary Note~12 and Supplementary Table~S16).

A far more stringent test of physical internalization is whether a purely one-dimensional sequence model---receiving zero three-dimensional atomic coordinates during training or inference---spontaneously recovers active-pocket geometry in real crystal structures, and survives two classical structural-biology confounds. Projecting ZYMA's 1D residue-level catalytic probabilities onto $7{,}964$ independent BioLiP X-ray enzyme--ligand crystals ($2.83\text{M}$ residues)~\citep{zhang2024biolip2} reveals a steep radial decay away from the bound ligand: residues within the $0\text{--}4\text{ \AA}$ first coordination shell attain $38.1\times$ enrichment over distal bulk ($>12\text{ \AA}$), yielding a per-crystal $<6\text{ \AA}$ ligand-binding pocket median AUROC of $0.782$ versus $0.593$ ($1.12\times$ enrichment) for an amino-acid-identity prior, with crystal renderings showing predicted probability wrapping tightly around the substrate cleft while distal domains remain silent (Fig.~\ref{fig:mechanistic}c,d; Extended Data Fig.~3e,f,h and Extended Data Fig.~5g). Because catalytic cores are classically enriched in polar and ionizable side chains such as histidine, aspartate and cysteine~\citep{bartlett2002catalytic}, sequence models are routinely suspected of relying on residue-composition shortcuts. Stratifying all $20$ amino acids across $12$ radial shells ($240$ cells; Fig.~\ref{fig:mechanistic}e and Extended Data Fig.~3g) rules out this confound: chemically inert hydrophobic pocket-wall residues (Val, Pro, Leu and Ala) exhibit $52\text{--}62\times$ first-shell enrichment. Because no composition heuristic can distinguish a cavity-lining valine or leucine from the identical residue buried inside the hydrophobic core, catalytic supervision must induce sensitivity to concave 3D pocket microenvironments strictly from primary sequence. Ruling out composition still leaves a subtler confound: active pockets are evolutionarily conserved, so protein language models might locate them through sequence homology or conservation statistics. Two targeted controls address both confounds. First, exact BLOSUM62 global alignment of all $7{,}588$ valid crystals against all $43{,}610$ EasIFA training sequences shows that $<6\text{ \AA}$ pocket-recovery AUROC peaks on strictly orphan enzymes ($<30\%$ sequence identity, $n=2{,}968$, median $0.832$ versus $0.718$ on $>50\%$ homologs; Supplementary Table~S24). Probability diagnostics show this reflects a sharp concentration regime shift rather than degraded homolog recognition: on close homologs ($>50\%$ identity), supervision collapses probability onto the $2\text{--}4$ core catalytic residues---lifting Top-1 and Top-5 catalytic precision to $36.7\%$ and $35.3\%$ (versus $29.6\%$ and $29.4\%$ on orphans) while assigning exact zero probability to $44.8\%$ of surrounding $<6\text{ \AA}$ pocket residues (versus only $4.2\%$ on orphans)---whereas on orphans the model maps the broader binding cleft smoothly. Second, across a homology-stratified $900$-crystal cohort, ZYMA outperforms a zero-shot frozen ESM-2 650M evolutionary-conservation null (mean AUROC $0.777$ versus $0.714$, $p=6.0\times 10^{-30}$), with its widest advantage emerging precisely in the $<30\%$ orphan stratum where evolutionary signal is weakest ($0.801$ versus $0.710$, $+0.091$, $p=5.3\times 10^{-23}$; Supplementary Fig.~S3, Table~S13 and Note~20). Together, these controls establish sequence-to-pocket physical attribution beyond both residue composition and evolutionary conservation, distinct from experimental mechanistic proof.

Subjecting these mechanistic representations to cross-scale stress testing across all six Enzyme Commission classes (EC1--EC6; $11$ benchmarks, $66$ cells; Fig.~\ref{fig:mechanistic}f) reveals an observability boundary governing where generalization succeeds or stalls. Whereas discrete classification and active-site localization remain uniformly strong across EC1--EC6, continuous $k_{\mathrm{cat}}$ regression on unseen $<40\%$ sequence-identity splits exhibits sharp class-dependent divergence (Fig.~\ref{fig:mechanistic}g). On oxidoreductases (EC1), lyases (EC4) and unimolecular isomerases (EC5)---where the rate-limiting barrier is largely encoded by single-substrate bond topology and enzyme fold---ZYMA delivers substantial blind gains over official CataPro, lifting unseen EC5 $R^2$ more than sixfold from $0.059$ to $0.370$. On EC6 ligases, however, both ZYMA and CataPro fall below $R^2=0$ ($-0.146$ and $-0.044$). Controlled enzymatic comparison rules out a generic inability to model nucleotide-coupled catalysis: on the exact same $<40\%$ split, ZYMA accurately predicts ATP-dependent kinases (EC~2.7; $\Delta\mathrm{MAE}=+0.134$, $q=2.8\times 10^{-5}$; Supplementary Table~S10). Instead, EC6 ligases ($n=237$) catalyze multi-substrate covalent bond formation in which essential macromolecular or nucleotide cosubstrates---such as tRNA in aminoacyl-tRNA synthetases or CoA---are omitted from standard single-substrate kinetic inputs~\citep{wang2025catapro,boorla2025catpred}, revealing a missing-partner observability ceiling that cannot be overcome without complete stoichiometry. The converse experiment directly verifies this principle (Fig.~\ref{fig:mechanistic}h and Extended Data Fig.~2c): unlike cosubstrate-incomplete ligase turnover, an enzyme's optimal pH ($\mathrm{pH}_{\mathrm{opt}}$) is governed by the electrostatic microenvironment of surface and active-site ionizable residues encoded directly in the primary sequence~\citep{gado2025ephod}. On the locked EpHod blind set ($N=986$), ZYMA elevates $R^2$ from $0.51$ to $0.621$ ($\mathrm{MAE}=0.48\text{ pH}$, $86.6\%$ within $\pm 1\text{ pH}$), transferring smoothly across all six EC classes (Extended Data Fig.~2h and Extended Data Fig.~4b,f) whenever the governing biophysics is completely observable from the input.

Finally, a second hallmark of mechanistic grounding is calibrated boundary awareness---knowing not only when a prediction is accurate, but when it should be withheld. High-resolution selective-prediction risk--coverage analysis across $N=341{,}726$ locked blind predictions spanning nine tasks reveals a sharp biophysical dichotomy separating epistemic from aleatoric uncertainty~\citep{hullermeier2021aleatoric} (Fig.~\ref{fig:mechanistic}i--k; four-scale area under the risk--coverage curve, AURC, in Extended Data Fig.~2j). On discrete mechanistic, active-site and specificity endpoints (Fig.~\ref{fig:mechanistic}i,k), ground truth reflects well-defined stereoelectronic rules or binary molecular recognition; residual error is therefore predominantly epistemic---arising from incomplete model knowledge---and concentrates tightly in low-confidence predictions. Abstaining on uncertain inputs eliminates $100\%$ of blind errors at $20\%$ retained coverage on EnzMap-Regio and ESP, reaches zero error at $50\%$ coverage on EnzymeCAGE, and cuts risk by $87\text{--}91\%$ on M-CSA and EasIFA (pooled $\mathrm{AURC}=0.17\text{--}0.50$). On continuous kinetic ($K_m$, $k_{\mathrm{cat}}$) and tandem $\mathrm{MS}^2$ endpoints (Fig.~\ref{fig:mechanistic}j), by contrast, the identical abstention criterion lowers risk by only $2\text{--}15\%$ ($\mathrm{AURC}=0.94\text{--}0.95$). Rather than reflecting calibration failure alone, this plateau faithfully mirrors measurement physics: bulk kinetic constants and collision-induced spectra carry irreducible aleatoric variance across buffer ionic strength, cofactor concentrations, temperature drift and instrument collision-energy calibrations. Risk--coverage analysis thus establishes an actionable operational boundary for AI-guided experimentation~\citep{rankovic2026gollum}: high-confidence discrete catalytic predictions support low-false-positive retrospective triage, whereas continuous bulk assays remain bounded by experimental reproducibility.

\subsection*{Mechanistic generalization and empirical boundaries in open-world biochemistry}

\begin{figure*}[p]
\centering
\includegraphics[width=\textwidth,height=0.70\textheight,keepaspectratio]{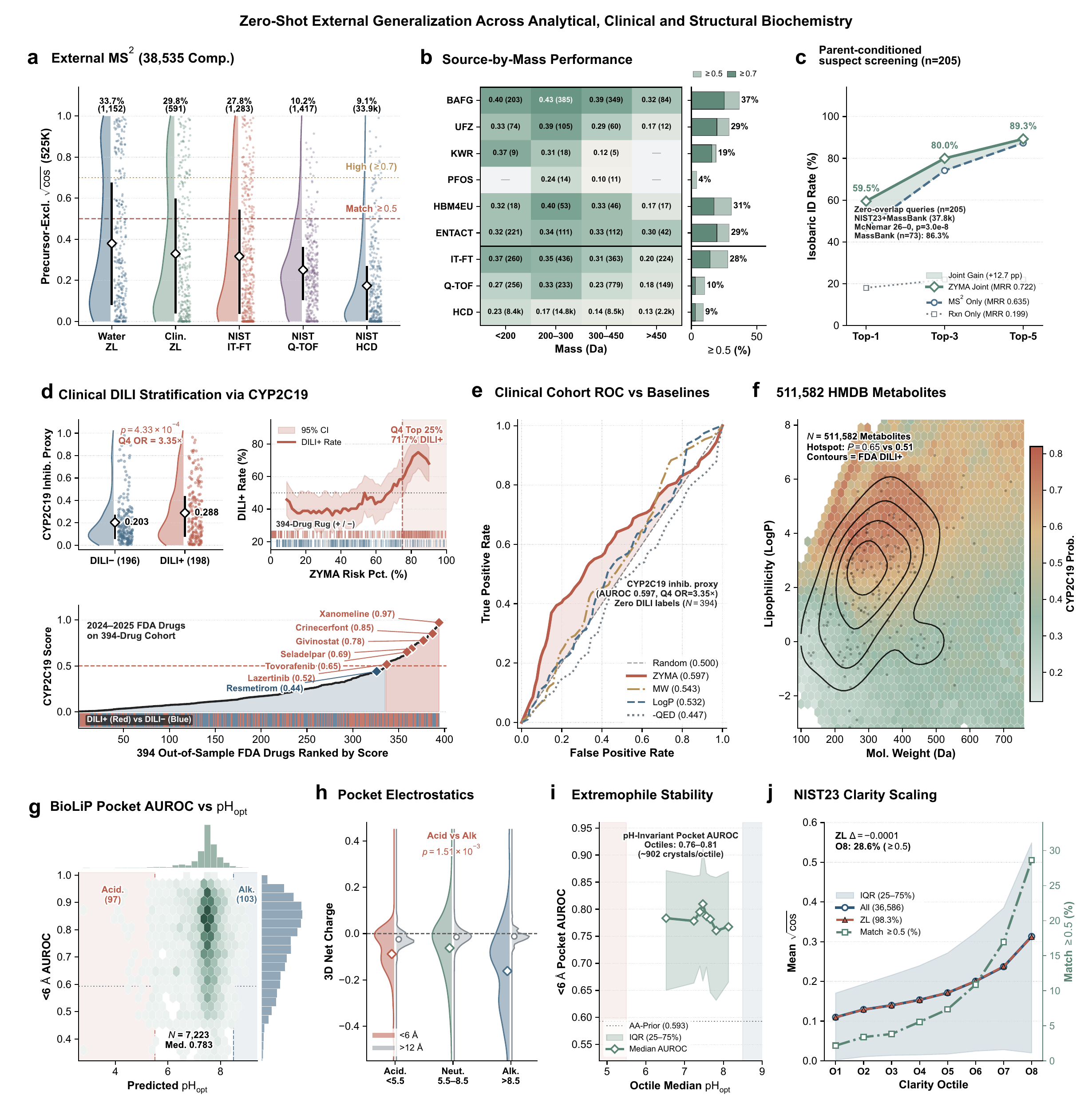}
\caption{\textbf{Mechanistic generalization and empirical boundaries across open-world spectra, pharmacology and extremophile crystals.} Frozen models are evaluated zero-shot without retraining across $46{,}893$ labelled catalog entities and $511{,}582$ unlabelled HMDB metabolites ($558{,}475$ total). \textbf{a}, Precursor-excluded $\sqrt{I}$-cosine distributions across $38{,}535$ external MS/MS compounds ($\sim 525{,}000$ spectra; $36{,}586$ NIST23, $1{,}949$ MassBank): zero-leak MassBank water ($33.7\%$ at $\sqrt{I}$-cosine $\ge 0.5$, compatible with Schymanski Level-3 candidate prioritization workflows), clinical/biomonitoring ($29.8\%$), NIST23 IT-FT ($27.8\%$), Q-TOF ($10.2\%$) and HCD ($9.1\%$). \textbf{b}, Nine-source by four-mass-bin fidelity matrix covering six MassBank cohorts (BAFG, UFZ, KWR, PFOS, HBM4EU, US EPA ENTACT) and three NIST23 instrument classes, with right-hand $\ge 0.5$ and $\ge 0.7$ match bars. \textbf{c}, Double-zero-leak parent-conditioned transformation-product screening across $37{,}752$ external NIST23 and MassBank compounds ($n=205$ queries; $\pm 10\text{ ppm}$ isobaric decoys): ZYMA Joint reaches $59.5\%$ Top-1, $80.0\%$ Top-3 and $89.3\%$ Top-5 ($\mathrm{MRR}=0.722$) versus $\mathrm{MS}^2$-only ($46.8\%$ Top-1, $\mathrm{MRR}=0.635$; exact McNemar $26\text{--}0$, $p=3.0\times 10^{-8}$; MassBank $n=73$: $53.4\%\to 86.3\%$). \textbf{d}, Zero-toxicity-label DILI stratification on $N=394$ zero-leak FDA drugs ($198$ DILI+, $196$ DILI$-$) using ZYMA's CYP2C19 proxy (Q4 $\mathrm{OR}=3.35\times$, $71.7\%$ DILI+, Fisher $p=8.3\times 10^{-7}$), alongside seven representative 2024--2025 FDA approvals (exploratory $n=15$ USPI CYP2C19 audit: $\mathrm{AUROC}=0.800$, one-sided $p=0.038$, two-sided $p=0.075$; $4/5$ in Top~6). \textbf{e}, Zero-toxicity-label ROC curves on $N=394$ zero-leak FDA drugs for ZYMA CYP2C19 ($\mathrm{AUROC}=0.597$), MW ($0.543$), $\mathrm{LogP}$ ($0.532$) and $-\mathrm{QED}$ ($0.447$). \textbf{f}, HMDB ($511{,}582$ metabolites) CYP2C19 probability map in $\mathrm{MW}$--$\mathrm{LogP}$ space (mean $P=0.65$ inside the lipophilic hotspot vs $0.51$ outside) overlaid with FDA DILI+ kernel-density contours. \textbf{g}, BioLiP crystal atlas ($7{,}964$ total crystals; $N=7{,}223$ valid structures with sequence-predicted $\mathrm{pH}_{\mathrm{opt}}$, matched-subset median $<6\text{ \AA}$ pocket $\mathrm{AUROC}=0.783$; acidophiles $n=97$, alkaliphiles $n=103$). \textbf{h}, Near-pocket ($<6\text{ \AA}$) minus distal ($>12\text{ \AA}$) 3D pH-7 formal net-charge shift across sequence-predicted pH regimes (acidophiles vs alkaliphiles, Mann--Whitney $p=1.51\times 10^{-3}$). \textbf{i}, Per-crystal $<6\text{ \AA}$ pocket $\mathrm{AUROC}$ across eight predicted $\mathrm{pH}_{\mathrm{opt}}$ octiles ($\sim 902$ crystals/octile, medians $0.76\text{--}0.81$ vs amino-acid prior $0.593$). \textbf{j}, NIST23 clarity-octile scaling trend ($n=36{,}586$ compounds, $98.3\%$ zero-leak; full versus zero-leak $\Delta=-0.0001$, reaching $28.6\%$ match $\ge 0.5$ in O8).}
\label{fig:external_validation}
\end{figure*}

In open-world scientific prediction, genuine mechanistic generalization is evidenced not by uniformly inflated averages across arbitrary external datasets, but by structured, physicochemically diagnostic boundaries---sustaining zero-retraining transfer where governing mechanisms persist while diverging predictably across activation-energy, bond-energy or biological-pathway boundaries. To evaluate this criterion directly, we applied frozen ZYMA checkpoints---without retraining or threshold tuning---to $46{,}893$ experimentally labelled external entities spanning tandem mass spectrometry, clinical pharmacology and enzyme crystallography alongside $511{,}582$ unlabelled HMDB human metabolites, auditing both full catalogs and strictly deduplicated zero-leak strata (Fig.~\ref{fig:external_validation}). Across six external MassBank environmental and biomonitoring cohorts and three NIST23 instrument classes (Fig.~\ref{fig:external_validation}a,b,j; Extended Data Fig.~3i--k), predictive fidelity closely tracks gas-phase internal-energy deposition and kinetic competition among dissociation channels. Performance peaks under resonant ion-trap collision-induced dissociation (IT-FT; $27.8\%$ of compounds achieving $\sqrt{I}$-cosine $\ge 0.5$) and on zero-leak European water-monitoring cohorts ($33.7\%$) characterized by moderate collision energies and strong chemical-domain overlap with MSnLib---supporting \textit{in silico} candidate prioritization compatible with Schymanski Level-3 workflows~\citep{schymanski2014confidence}---where gentle activation predominantly accesses canonical $\mathrm{C\text{--}C}$, $\mathrm{C\text{--}N}$ and $\mathrm{C\text{--}O}$ primary cleavage hierarchies under mobile-proton $[\mathrm{M}+\mathrm{H}]^+$ activation; moreover, full-catalog and strictly zero-leak NIST23 scaling curves across spectral-clarity octiles virtually coincide ($\Delta = -0.0001$), ruling out spectral-library memorization. Conversely, accuracy attenuates predictably across two physical boundaries: beam-type collision-induced dissociation on Q-TOF (eV scale) and higher-energy collisional dissociation (HCD, compounded by NCE-to-eV energy-scale conversion), where higher internal energy opens higher-barrier secondary gas-phase rearrangements and consecutive fragmentation channels; and perfluorinated pollutants such as PFOS, whose high $\mathrm{C\text{--}F}$ bond dissociation energy and strong inductive electron withdrawal suppress canonical heterolytic cleavages and shift negative-mode fragmentation toward sulfonate-centered pathways outside endogenous biological spectra.

In environmental exposomics and untargeted metabolomics, most real transformation products are absent from reference spectral libraries, leaving single-spectrum prediction constrained by the non-injectivity of the forward structure-to-fragmentation mapping~\citep{zahn2024transformation}: within narrow exact-mass windows, multiple constitutional isomers generate nearly indistinguishable spectra, rendering inverse structural elucidation ill-posed. Coupling ZYMA's mass-conserving reaction network with its $\sqrt{I}$ MS/MS scorer regularizes this inverse problem by intersecting two orthogonal physical observables---condensed-phase transformation reachability and gas-phase ion-dissociation likelihood (Fig.~\ref{fig:external_validation}c; Extended Data Fig.~3l; Supplementary Fig.~S4h and Table~S14). Across $205$ strictly double-zero-leak $[\mathrm{M}+\mathrm{H}]^+$ parent--product queries evaluated against real in-catalog isobaric decoys, adding a symmetric reaction-network reachability bonus ($\lambda = 0.35$) raises Top-1 identification from $46.8\%$ ($\mathrm{MS}^2$-only) to $59.5\%$, and from $53.4\%$ to $86.3\%$ on the environmental MassBank water cohort. This gain is strictly zero-regression across all $205$ queries (exact two-sided McNemar $26\text{--}0$, $p=3.0\times 10^{-8}$). although finite-step rollouts currently reach $22.0\%$ of queries (concentrated in the environmental subset, $45/127$, versus $0/78$ in metabolic branches), unreached queries fall back cleanly to $\mathrm{MS}^2$-only ranking without penalty, alleviating constitutional-isomer degeneracy while avoiding the support-truncation bias of closed rule engines.

In clinical pharmacology and toxicology, drug-induced liver injury (DILI) is a mechanistically heterogeneous clinical phenotype integrating reactive-metabolite covalent modification, bile-salt export pump inhibition, mitochondrial dysfunction and adaptive immune responses. Accordingly, a CYP2C19 model trained solely on \textit{in vitro} single-isoform inhibition assays without hepatotoxicity labels should behave across $394$ strictly zero-leak FDA-approved drugs as a mechanism-specific Phase-I active-pocket interaction probe rather than a pan-DILI predictor, as inflated global discrimination would signal bulk physicochemical confounding. Observed performance matches this expectation (Fig.~\ref{fig:external_validation}d,e; Extended Data Fig.~1e,g,h): while global DILI discrimination remains modest ($\mathrm{AUROC}=0.597$), drugs in the top predicted CYP2C19 quartile carry more than triple the clinical DILI odds ($\mathrm{OR}=3.35\times$, $p=8.3\times 10^{-7}$), surpassing training-split-matched fingerprint baselines and bulk physicochemical descriptors and agreeing with max-pooled predictions from the frozen 18-isoform human CYP450 probe (Supplementary Fig.~S2 and Tables~S12 and~S17). An exploratory small-sample audit of all $15$ retrospective 2024--2025 FDA small-molecule approvals against official US Prescribing Information (USPI) and NIH LiverTox further distinguishes direct active-pocket interaction (substrate or inhibition) from nuclear-receptor transcriptional regulation (Supplementary Note~20 and Table~S23): ZYMA separates the five drugs with documented clinical CYP2C19 involvement at an exact $\mathrm{AUROC}=0.800$ (one-sided $p=0.038$, two-sided $p=0.075$), placing $4/5$ within the Top~6 (Xanomeline, Crinecerfont, Suzetrigine and Tovorafenib) and ranking inhaled Ensifentrine---the sole approval without systemic CYP drug--drug interaction warnings---last, while showing null enrichment for generic hepatotoxicity warnings or LiverTox scores. The lone lower-ranked positive, Vorasidenib, is cleared by CYP1A2 and upregulates CYP2C19 via nuclear-receptor-mediated transcriptional induction rather than direct active-pocket interaction.

Extending the representation to all $511{,}582$ unlabelled HMDB human metabolites resolves a lipophilic CYP2C19 hotspot overlapping clinical DILI occupancy in $\mathrm{MW}$--$\mathrm{LogP}$ space (Fig.~\ref{fig:external_validation}f; Extended Data Fig.~3a,b), yet global rank correlation between metabolome-wide motif lift and clinical DILI+ prevalence across common structural alerts is non-significant. Joint analysis with the $394$ FDA clinical outcomes shows that this global cancellation arises from orthogonal metabolic clearance pathways (Extended Data Fig.~1a--d,f): clinical hepatotoxicity partitions into Phase-I cytochrome P450 oxidative bioactivation (furan/thiophene, aromatic amines and aryl halides showing high risk and monotonic cumulative dose--response), hydrophilic clearance (polyols, aliphatic alcohols and phosphate esters clustering at low risk) and Phase-II conjugation-mediated toxicity. Carboxylic acids exemplify this inversion, displaying the steepest negative CYP2C19 lift alongside $67.1\%$ clinical DILI+ prevalence---mirroring physiological deprotonation that excludes anionic carboxylates from the neutral hydrophobic CYP2C19 cavity (unlike acidic-substrate-preferring CYP2C9) while predisposing them to Phase-II pathways such as UGT-catalyzed acyl-glucuronidation or acyl-CoA thioester formation into protein-reactive electrophiles~\citep{kirchmair2015predicting} (with sulfonamides reflecting immune-mediated hypersensitivity). Multivariable residualization across $15$ refined pharmacophores controlling for bulk lipophilicity, molecular weight and topological polar surface area ($\mathrm{TPSA}$; Supplementary Table~S25 and Supplementary Fig.~S5g,h) raises explained variance by $+20.7\text{ pp}$ over bulk descriptors alone ($R^2=11.4\%$ to $32.1\%$) and exposes a polarity-induced Simpson's reversal: unadjusted scores superimpose macroscopic desolvation and hydrophobic-cavity partitioning penalties (driven by high $\mathrm{TPSA}$) onto intrinsic local active-pocket binding/inhibition propensity. Consequently, catechols/hydroquinones appear negative both unadjusted and after controlling for $\mathrm{LogP}+\mathrm{MW}$ alone, but flip sharply positive once $\mathrm{TPSA}$ is controlled (while phenols shift from null to strongly positive and ionized carboxylates remain strongly negative), demonstrating that mechanistic attribution in molecular machine learning requires disentangling bulk partitioning thermodynamics from local pharmacophore interactions.

Finally, in structural enzymology, extremophilic evolution not only modulates global surface charge to maintain hydration and fold stability, but imposes concentrated selective pressure inside the catalytic cavity to remodel ionizable-residue microenvironments and buffer active-site $\mathrm{p}K_a$ values under extreme pH. Pairing ZYMA's two strictly sequence-only (zero-3D) predictors---optimal pH and residue-level catalytic probability---across $7{,}223$ valid BioLiP enzyme--ligand crystals ($7{,}964$ total; Fig.~\ref{fig:external_validation}g--i; Extended Data Fig.~3c,d) reveals significant near-pocket ($<6\text{ \AA}$) versus distal-bulk ($>12\text{ \AA}$) 3D pH-7 formal net-charge divergence between sequence-predicted acidophiles and alkaliphiles, while maintaining stable $<6\text{ \AA}$ pocket-recovery median $\mathrm{AUROC}$ ($0.76\text{--}0.81$ versus $0.593$ prior) across all pH strata (exploratory 3D co-folding spot-checks in Supplementary Note~19 and Table~S22). Anchoring valid crystals directly to independent wet-lab BRENDA/EpHod $\mathrm{pH}_{\mathrm{opt}}$ measurements eliminates predictor-to-predictor circularity (Supplementary Note~20, Table~S24 and Supplementary Fig.~S5b,c): on strictly double-zero-leak orphan crystals ($<30\%$ sequence identity), zero-3D pocket localization maintains a median $\mathrm{AUROC}$ of $0.825$ (with a more modest $0.649$ versus $0.561$ prior on the small wet-lab acidophile cohort). Experimentally confirmed alkaliphiles relative to acidophiles exhibit a significant positive formal net-charge remodeling inside the $<6\text{ \AA}$ pocket (crystal-level $p=6.0\times 10^{-3}$) whose magnitude is $2.6\times$ larger than in the $>12\text{ \AA}$ distal shell. ZYMA's dual zero-3D sequence predictions consistently recapitulate this experimentally validated spatial electrostatic gradient, joining gas-phase dissociation physics, orthogonal reaction--spectral regularization and Phase-I/II metabolic deconvolution to establish interpretable, mechanistically bounded generalization across open-world biochemistry.

\clearpage
\section*{Discussion}

Over the past decade, advances in scientific artificial intelligence have been driven primarily by static foundation models, while recent scientific agents have largely focused on orchestrating existing computational tools and experimental protocols \citep{swanson2025virtuallab,ghareeb2026robin,feng2026agenticprimer}. In formal domains such as theorem proving and program synthesis, deterministic evaluators score every candidate without noise, so maximizing reward steadily improves solutions \citep{romeraparedes2024funsearch,novikov2025alphaevolve,zhang2025dgm,yamada2025aiscientistv2}. Empirical biochemistry presents a different setting: experimental datasets are sparse, contain cross-laboratory measurement noise and span multiple physical scales from active-site electron rearrangement to whole-organism metabolism. When an autonomous system iteratively maximizes accuracy on a fixed validation split under these conditions, search tends to exploit dataset-specific curation conventions and sampling coincidences, inflating internal scores while degrading out-of-distribution generalization---mirroring the overconfidence and workflow drift documented in recent evaluations of frontier language models and biological agents \citep{mirza2025chembench,mitchener2025bixbench}. ZYMA offers a generalizable alternative by placing active falsification of unreliable designs at the centre of autonomous search. Combining adversarial out-of-distribution stress tests, complexity gating and basic chemical conservation laws as an empirical scientific verifier, the framework treats the selection, composition and refinement of candidate representations and priors---built atop human-specified physical primitives---as testable hypotheses \citep{jia2025hyperspace,joung2026reactionreview}. Across thirty-four benchmarks, the converged solutions reveal a concrete modeling principle: even when initialized from identical pretrained protein and chemical backbones, distinct scales select mutually incompatible inductive biases---whole-protein pooling that stabilizes optimal pH and temperature dilutes atomic electron conservation at the active-site scale, and solution-phase metabolic cascades versus gas-phase tandem mass spectrometry cannot share a single representation despite occupying adjacent stages of an analytical workflow.

Analyzing ZYMA's long-horizon evolution archive provides three reproducible design principles for scientific AI agents operating on noisy experimental data (Figs.~\ref{fig:framework}b,c and~\ref{fig:popperian}; Extended Data Fig.~1i--l and Extended Data Fig.~5a--f). First, \emph{explicit negative memory and cross-task transfer calibration are central to suppressing validation overfitting}. Just as experimental science relies on archived failed controls to rule out spurious signals, recording falsified designs in negative memory while continuously calibrating expected cross-domain transfer steers search away from bloated stacks and single-domain shortcuts toward compact, transferable priors; in counterfactual offline replay, this out-of-distribution gating consistently outperforms greedy validation selection on unseen chemistry. Second, \emph{multi-agent reasoning must be routed according to the physical structure of the task}. Contrary to the common expectation that multi-turn free-text debate uniformly improves reasoning, controlled ablations show that unconstrained verbal debate amplifies numerical variance and degrades generalization on noisy continuous enzyme-kinetic regression; reliable gains emerge only when discrete mechanistic conflicts governed by explicit valence and stoichiometry laws are routed to symbolic verification, while continuous physical quantities are routed to bounded statistical aggregation. Third, \emph{autonomous code and data-integrity auditing distinguishes genuine scientific agency from standard automated machine learning}. Several of ZYMA's largest blind-test breakthroughs stemmed not from deeper architectures, but from stagnation-triggered inspection of source code and data pipelines---correcting a single-residue sequence-indexing offset that masked sequence-only active-site accuracy, eliminating auxiliary database text leakage on cofactor prediction and quarantining a target-leaking metadata candidate on BioCatSet1. Explicitly separating human-provided physical primitives (the executable \textit{ElectronEvent} grammar, Kirchhoff conservation and $\sqrt{I}$ spectral invariants, and pretrained backbones) from agent-discovered interventions (cross-scale routing, negative-memory pruning and defect self-diagnosis; Supplementary Fig.~S6 and Table~S26) establishes a transparent, auditable standard for attributing capability in scientific AI agents.

Beyond algorithmic methodology, cross-scale diagnostics and external validation yield substantive insights for enzymology, analytical chemistry and clinical pharmacology. In \emph{mechanistic enzymology and protein engineering}, two critical misalignments emerge between statistical likelihood and physical or evolutionary reality. For elementary active-site electron-flow generation, decoder errors do not cancel as zero-mean noise under consensus voting, but concentrate onto syntactically frequent yet valence-violating truncation paths; Kirchhoff electron conservation must therefore restrict candidates to chemically valid states before statistical aggregation \citep{joung2025flower}. For mutational kinetics, although sequence-derived models substantially lower average turnover error on natural variants and detect deleterious substitutions with high sensitivity, the purifying-selection bias embedded in natural protein corpora leaves them poorly suited to identifying rare beneficial gain-of-function mutations \citep{narayan2025biocatset,lauko2025serinehydrolases}---a sobering reminder that low average error on natural-mutation benchmarks does not automatically translate into a reliable oracle for directed evolution. In \emph{structural enzymology and functional annotation}, unit-hypersphere angular alignment removes sample-frequency bias across long-tail Enzyme Commission hierarchies and closely related haem-fold cytochrome P450 paralogs. Equally striking, purely sequence-based catalytic supervision without three-dimensional coordinates not only identifies polar catalytic side chains, but strongly enriches chemically inert hydrophobic pocket-wall residues (Val, Pro, Leu and Ala), surpasses frozen protein-language-model evolutionary conservation on low-homology orphan enzymes, transitions adaptively from sharp catalytic-core localization on close homologs to broad binding-cleft mapping on distant orphans, and consistently recapitulates the localized active-pocket net-charge remodeling observed in independent wet-lab extremophile crystals. In \emph{analytical mass spectrometry and clinical pharmacology}, intersecting condensed-phase mass-conserving reaction reachability with gas-phase fragmentation scoring alleviates constitutional-isomer degeneracy in environmental transformation-product screening with zero regressions \citep{zahn2024transformation}; meanwhile, multivariable residualization across the human metabolome and zero-leak FDA drugs removes bulk polarity-driven (TPSA) pocket-exclusion masking, cleanly separating Phase-I CYP2C19 active-pocket interaction propensity from orthogonal Phase-II UGT acyl-glucuronidation and immune-mediated hepatotoxicity pathways to provide auditable chemical hypotheses for preclinical liability profiling \citep{kenakin2024knowmolecule,vantilborg2026edge}.

Synthesizing performance across all thirty-four benchmarks also provides a practical decision criterion before allocating large-scale compute: distinguishing \emph{algorithm-limited} bottlenecks, which respond to better physical priors and data auditing, from \emph{physical observability boundaries}, where governing variables are absent from the inputs and cannot be inferred by architecture search alone. Cross-class comparisons across all six Enzyme Commission classes illustrate this boundary clearly: when governing electrostatics are encoded directly in primary sequence (as in optimal pH), generalization transfers smoothly across all enzyme classes, whereas omitting essential macromolecular or nucleotide cosubstrates (such as tRNA or CoA) from single-substrate EC6 ligase inputs causes every model to fail simultaneously. Selective-prediction risk--coverage analysis similarly draws an actionable boundary between rule-governed discrete catalytic decisions (regioselectivity, active sites and substrate specificity), where confidence abstention drives error near zero for high-throughput triage, and continuous kinetic or tandem mass-spectrometric assays constrained by cross-laboratory variance in buffer conditions, temperature and collision-energy calibration \citep{rankovic2026gollum}. Specifically, our audits delineate four concrete ceilings that algorithm tuning alone cannot cross: incomplete multi-substrate stoichiometry in ligases; missing three-dimensional catalytic-cavity coordinates and sparse experimental matrices in orphan metalloenzyme superfamilies (such as BioCatSet1), motivating structure-aware protein language models and explicit ternary co-folding \citep{heinzinger2024prostt5,su2024saprot,abramson2024alphafold3,passaro2025boltz2,hayes2025esm3,lauko2025serinehydrolases}; open-shell single-electron transfer, radical-SAM catalysis and cytochrome P450 Compound~I redox chemistry outside closed-shell two-electron formalisms; and beam-type high-energy collisional rearrangements (HCD and Q-TOF) alongside perfluorinated carbon--fluorine energetics (such as PFOS) outside endogenous biological mass-spectral training distributions. Identifying these boundaries upfront prevents wasted compute on information-incomplete tasks and clarifies precisely which experimental measurements are needed next.

Clearly stating evidentiary boundaries is essential for building trust and guiding practical translation. Our sequence-only crystal pocket attribution, parent-conditioned water suspect screening, zero-leak FDA hepatotoxicity stratification, exploratory small-sample 2024--2025 approval audit and unlabelled human metabolome mapping represent retrospective computational validation on independent public experimental and clinical datasets rather than prospective in vivo, clinical or wet-lab mechanistic proof; predicted active pockets, transformation products and metabolic liabilities remain falsifiable hypotheses until directly tested experimentally. Several concrete extensions also remain open: finite-step reaction rollouts in parent-conditioned mass-spectrometric screening currently cover environmental degradation branches but have not yet bridged mammalian metabolic branches; clinical toxicology modeling should expand beyond single-isoform CYP2C19 probes to multi-isoform CYP3A4, CYP2D6 and CYP2C9 catalysis, dedicated Phase-II conjugation enzymes (UGT, SULT and GST) and immune-idiosyncratic pathways; and where one-dimensional sequence or closed-shell rules reach their limits, explicit three-dimensional protein--ligand--cofactor co-folding and open-shell radical, metalloenzyme and fluorinated reaction networks will be required. Looking ahead, integrating falsification-driven, uncertainty-calibrated self-evolving models with automated experimental workflows and community-shared prospective assays---such as site-directed mutagenesis kinetics, stable-isotope tracing and authentic-standard mass-spectrometric confirmation \citep{canty2026selfdriving}---offers a rigorous path toward closed-loop discovery across mechanistic enzymology, sustainable biocatalysis and hypothesis-driven toxicology.

\section*{Methods}

\subsection*{Dual-world autonomous discovery loop and Pareto archive}

To overcome structural bottlenecks that inner-loop updates alone cannot resolve (such as candidate-pool coverage, missing cofactors or readout calibration), ZYMA couples an online reaction world with a persistent outer falsification-driven discovery engine over an immutable, checksum-verified archive. Across all benchmarks, training (FIT), validation (VALID) and locked blind-test (TEST) splits are strictly separated; external zero-shot wet-lab assays remain excluded from evolution, and all TEST evaluations are executed strictly post-freeze. Every evolution state $g_k$ binds a non-scalarized multi-benchmark metric vector spanning all $D$ active benchmarks across the four physical scales,
\begin{equation}
\mathbf{m}(g_k)=\big(m_1(g_k),\ldots,m_D(g_k)\big),
\label{eq:task_metric_vector}
\end{equation}
together with versioned code, model, input and scorer checksums. Heterogeneous metrics are never collapsed into a single scalar promotion reward; instead, promotion follows non-scalarized Pareto dominance ($g_a \succ g_b$ iff $m_i(g_a)\ge m_i(g_b)$ across evaluated domains with strict gain on at least one).

A two-tier controller architecture (an outer reasoning controller paired with inner code-execution worker agents; exact model endpoints, hyperparameters and version digests are archived in Supplementary Table~S20 and the repository manifest) executes five coupled primitives:
\begin{enumerate}
\item \textbf{Chemical Failure-Mechanism Atlas:} VALID-only failure traces are clustered along three chemical coordinates---\emph{conservation/validity}, \emph{reaction-center/EC mechanism} and \emph{cross-domain transfer}---converting raw errors into falsifiable biochemical diagnoses.
\item \textbf{Multi-Benchmark Research World Model:} Conditioned on the failure atlas and prior distilled principles, the outer controller proposes mutually exclusive cross-axis hypotheses, each declaring a predicted normalized transfer vector $\hat{\Delta}\mathbf{s}\in\mathbb{R}^{D}$ and an explicit falsification criterion. Candidates are prioritized for dispatch by an asymmetric L1 utility normalized by estimated GPU resource allocation $c_{\mathrm{GPU}}$ (bounded below by a floor $c_{\min}$ and applying a $2\times$ downside penalty for predicted negative transfer),
\begin{equation}
\mathrm{U}(\hat{\Delta}\mathbf{s}, c_{\mathrm{GPU}})
= \frac{\sum_{j=1}^{D}\max(0,\hat{\Delta}s_j) - 2\sum_{j=1}^{D}\left|\min(0,\hat{\Delta}s_j)\right|}{\max(c_{\min},\, c_{\mathrm{GPU}})},
\label{eq:zyma_pareto_ev}
\end{equation}
prioritizing zero-GPU mechanistic interventions before committing isolated single-GPU runs.
\item \textbf{Deterministic Integrity and Execution Gate:} Before execution, a deterministic verifier rejects any proposal referencing held-out TEST paths or flags, verifies implementation-to-hypothesis consistency and enforces isolated single-GPU dispatch.
\item \textbf{Causal Transfer Calibration Ledger:} After paired VALID scoring, ZYMA computes the transfer residual $\mathbf{e} = \Delta\mathbf{s}_{\mathrm{true}} - \hat{\Delta}\mathbf{s}$ (Extended Data Fig.~5d) and distills each promoted or falsified trial into a structured chemical principle or anti-pattern.
\item \textbf{Stagnation Circuit-Breaker and Code/Data Self-Diagnosis:} After sustained consecutive falsifications without validation gain (threshold archived in Supplementary Table~S20), ZYMA pauses hyperparameter search, inspects source code and FIT/VALID schemas for indexing, unit or configuration defects, integrates zero-leakage cross-domain representations and synthesizes syntax-verified updates.
\end{enumerate}

\subsection*{Popperian minimax falsification, complexity gating and counterfactual replay}

Long-horizon autonomous evolution over a fixed validation set $\mathcal{D}_{\mathrm{val}}$ induces both adaptive validation overfitting and validation--generalization mismatch. Conceptually, ZYMA frames model promotion without accessing held-out test sets as a zero-sum \textit{falsification-driven minimax game} between a Proposer Agent $\pi_P$ (producing candidate model $M_{\pi_P}$ trained on $\mathcal{D}_{\mathrm{fit}}$) and an Adversarial Falsifier Agent $\pi_F$ evaluating worst-case group-disjoint internal distribution-shift strata $Q \in \mathcal{Q}_{\pi_F}(\mathcal{D}_{\mathrm{fit}})$ under task score $S$ and validation information regularizer $\lambda_{\mathrm{info}}\,\mathcal{I}(M_{\pi_P};\mathcal{D}_{\mathrm{val}})$:
\begin{equation}
\max_{\pi_P}\;\min_{Q \in \mathcal{Q}_{\pi_F}(\mathcal{D}_{\mathrm{fit}})}\;\mathbb{E}_{(x,y)\sim Q}\!\big[S\big(M_{\pi_P}(x),y\big)\big] \;-\; \lambda_{\mathrm{info}}\,\mathcal{I}\big(M_{\pi_P};\,\mathcal{D}_{\mathrm{val}}\big).
\label{eq:popperian_minimax}
\end{equation}
In the live promotion engine, Eq.~(\ref{eq:popperian_minimax}) is operationalized through four executable checks (gate parameters in Supplementary Table~S20): (i) \textit{multi-axis worst-case OOD evaluation}, taking the minimum score $S_{\mathrm{OOD}}^{\min} = \min(S_{\mathrm{OOD}}, S_{\mathrm{mod}}, S_{\mathrm{open}})$ across primary structural shift ($S_{\mathrm{OOD}}$, spanning Murcko-scaffold, $<40\%$ sequence-homology or DOI-disjoint splits), modality-dropout ($S_{\mathrm{mod}}$) and open-set ($S_{\mathrm{open}}$) stress tests; (ii) \textit{validation-to-OOD shift-gap gating}, rejecting candidates whose mirage gap $\Delta_{\mathrm{gap}} = S_{\mathrm{VALID}} - S_{\mathrm{OOD}}^{\min}$ exceeds the gate tolerance $\tau_{\mathrm{gap}}$ unless an explicit OOD-dominant promotion overrides a higher-VALID overfit incumbent; (iii) \textit{linear Occam/MDL complexity gating}, requiring net holdout gain $\Delta S_{\mathrm{holdout}} > \lambda_{\mathrm{MDL}}(M_{\mathrm{ens}}-1) + \epsilon$ over ensemble size $M_{\mathrm{ens}}$ (with linear penalty weight $\lambda_{\mathrm{MDL}}$ and numerical margin $\epsilon$); and (iv) \textit{static-code shortcut and artefact-size auditing}, scanning candidate code for OOD-fragile shortcuts (such as EC3-prefix lookup, candidate bloat or unguarded column indexing) and oversized model artefacts. Refuted episodes are archived into Dual-Channel Memory ($\mathcal{M}_P \times \mathcal{M}_F$), pairing transferable physical priors ($\mathcal{M}_P$) with failure anti-patterns ($\mathcal{M}_F$) injected into subsequent proposal contexts.

\textbf{Counterfactual offline replay.} To evaluate OOD selection without gating tautology, we replayed the complete uncapped archive of logged promotion calls across paired workspaces (Supplementary Fig.~S1 and Table~S18), comparing the Popperian-gated champion against an IID-greedy policy that unconditionally maximizes internal VALID score on the identical held-out internal OOD split via a two-sided paired Wilcoxon signed-rank test.

\subsection*{Test-time mechanistic verification and task-aware routing}

To mitigate language-model fragility on biochemical transformations without per-task retraining, ZYMA wraps its shared enzymatic reasoning policy with a training-free test-time mechanistic verifier. For each query $q$, FIT-only chemical similarity retrieval (Chem-RAG) constructs multi-scale exemplar contexts across complementary neighborhood radii $k \in \mathcal{K}$, producing candidates $\{a^{(k)}\}_{k\in\mathcal{K}}$. A deterministic RDKit diagnostic operator $\Phi_{\mathrm{chem}}(q, a)$ evaluates SMILES and valence validity, heavy-atom stoichiometric deltas ($\Delta\mathrm{Formula}$, $\Delta\mathrm{MW}$ and elemental balances), EC cofactor compatibility and characteristic leaving-group or ring-topology changes.

Routing is sparse and task-aware. On discrete regioselectivity, unanimous multi-scale vote agreement takes a zero-overhead fast path, whereas disagreement invokes $\Phi_{\mathrm{chem}}$ and triggers a single targeted counterfactual mechanistic refutation round presenting competing candidates alongside RDKit diagnostics (with cofactor conditions similarly checked against physical alarms). On continuous kinetic regression for kinetic property $t_{\mathrm{kin}}$, where unconstrained verbal debate amplifies numerical variance, ZYMA routes directly to median aggregation in $\log_{10}$ space filtered by property-specific physical bounds $[y_{\min}(t_{\mathrm{kin}}),\, y_{\max}(t_{\mathrm{kin}})]$:
\begin{equation}
\hat{y}_{\mathrm{kin}}
= 10^{\operatorname{median}\!\left\{\log_{10} a^{(k)} \,:\, a^{(k)} \in [y_{\min}(t_{\mathrm{kin}}),\, y_{\max}(t_{\mathrm{kin}})]\right\}}.
\label{eq:zyma_log_median}
\end{equation}
Failed validation instances are logged exclusively on VALID splits (refused on TEST by hard assertion) to update the outer discovery controller.

\subsection*{Scale I: active-site electron conservation and zero-3D pocket localization}

\textbf{Partial catalytic mechanisms (M-CSA).} Complete next-step \textit{ElectronEvent} move sets are predicted from partial active-site drawings (retaining unsupported API entries in source denominators). Candidate electron paths $p$ are reranked by discrete Kirchhoff relay-atom continuity---quantifying the closed relay-atom fraction of intermediate handoff atoms $V_{\mathrm{relay}}(p)$ among all participating atoms $V(p)$,
\begin{equation}
K_{\mathrm{relay}}(p) = \frac{|V_{\mathrm{relay}}(p)|}{|V(p)|},
\label{eq:kirchhoff_conservation}
\end{equation}
paired with directional electron-handoff continuity, chemistry-filtered Minimum Bayes Risk (MBR) consensus and active-site reranking over beam candidates (earlier reranker iterations additionally tested a step-normalized atom-level degree-imbalance penalty; full ablation in Supplementary Table~S25, Panel~A, and Supplementary Fig.~S5e).

\textbf{Zero-3D active-site localization (EasIFA) and orphan scope (BioCatSet1).} Without supplying any three-dimensional atomic coordinates during training or inference, ZYMA trains a sequence-only residue-level ensemble (nine members on the full route and six members on the sequence-only drop route) combining frozen and adapted protein language representations with substrate/reaction fingerprints under class-balanced focal/binary cross-entropy loss and sequence-grouped OOD cross-validation. Sequence-only predictions are refined by explicit one-residue index-offset correction, post-logit multi-homolog structural-alphabet (3Di) and protein-language retrieval fusion, and an analytic negative-binomial expected-F1 count decoder that selects the predicted active-site count $k^*$ maximizing expected F1 over descending calibrated residue probabilities $\{p_i\}$ under a negative-binomial prior $N \sim \mathrm{NB}(\mu, \kappa)$ on the true active-site count (mean $\mu$ estimated from total probability mass and sequence length, dispersion $\kappa$):
\begin{equation}
k^* = \arg\max_{k} \; \mathbb{E}_{N \sim \mathrm{NB}(\mu, \kappa)}\!\left[\frac{2 \sum_{i=1}^{k} p_i}{k + N}\right].
\label{eq:nb_ef1}
\end{equation}
On the small-sample orphan metalloenzyme benchmark BioCatSet1, ZYMA uses Platt-calibrated bagging of product-kernel support vector classifiers over enzyme embeddings and substrate descriptors with exact-substrate-match override under family- and scaffold-disjoint OOD gates.

\subsection*{Scale II: continuous enzyme kinetics, optimal biophysics and reaction conditions}

Across continuous turnover, affinity, catalytic-efficiency and optimal-condition benchmarks (CatPred $k_{\mathrm{cat}}/K_m/K_i$, DLKcat, CataPro $k_{\mathrm{cat}}/K_m$, CatEff, Gleghorn, DeepET $T_{\mathrm{opt}}$ and EpHod $\mathrm{pH}_{\mathrm{opt}}$), ZYMA concatenates complementary whole-protein language-model embeddings (mean- and attention-pooled) with RDKit physicochemical descriptors, multi-radius molecular fingerprints and sequence-derived catalytic-pocket attention features. Models are trained in $\log_{10}$ space under Huber/MSE objectives via compact out-of-fold stacked nonlinear residual ensembles (gradient-boosted trees, kernel ridge regression and residual multilayer perceptrons with FIT-only scaling and early stopping). Structured regioselectivity (EnzMap-Regio) and mutant bioreaction kinetics (BioRxn-Kin) use the shared enzymatic policy with FIT-only Chem-RAG and sparse test-time routing, whereas bioreaction cofactor prediction (BioRxn-Cofactor) uses a strictly input-only (no auxiliary database) DOI-masked embedding-bag retrieval head.

\subsection*{Scale III: evolutionary function annotation, substrate specificity and CYP450 selectivity}

Rather than forcing a single classifier across heterogeneous evolutionary tasks, autonomous search converged onto scale- and regime-matched matching geometries. Across hierarchical Enzyme Commission and reaction-retrieval benchmarks (ECREACT-EC, CARE-Easy, open-set EC3-disjoint CARE-Hard and ReactZyme), enzyme and reaction representations are L2-normalized onto the unit hypersphere ($\hat{\mathbf{z}} = \mathbf{z}/\|\mathbf{z}\|_2$) and scored by temperature-scaled cosine similarity against FIT-derived multi-homolog prototypes. On EnzymeCAGE, a regime-switching router applies seen-enzyme set ranking to observed enzymes and double-masked cross-fit matching to unseen enzymes; on ESP, calibrated gradient-boosted tree and neural predictions are fused with group-level calibration; on CLEAN, multi-way reciprocal-rank fusion (RRF) integrates protein-language probes with local Smith--Waterman alignment coverage; and on single- and multi-isoform CYP450 selectivity (CYP2C19 and 18-CYP), similarity-gated mixtures of experts combine molecular kernel, tree and neural predictors under Murcko-scaffold and DOI-disjoint OOD validation.

\subsection*{Scale IV: conserved reaction-network navigation, electron-level world model and gas-phase MS/MS}

ZYMA decouples strategic control from domain execution via typed native adapters that preserve each domain's chemical state, action space and native evaluation semantics (Table~\ref{tab:reactionworld_adapters}) \citep{bran2024chemcrow,boiko2023coscientist,hafner2024envipath,mayahi2026fairtps,ribeiro2018mcsa,brungs2025msnlib}. For cofactor-incomplete reaction networks, functional-role hypotheses are separated from atom-bearing co-reactants so that source-audited environment hypotheses can be tested alongside an always-retained source-only control.

\begin{table}[t]
\centering
\small
\renewcommand{\arraystretch}{1.12}
\caption{\textbf{Scale-resolved task-native interfaces across all 34 ZYMA benchmarks.} The shared runtime coordinates eight native interface families spanning all 34 benchmarks (Scale~I: 4; Scale~II: 12; Scale~III: 9; Scale~IV: 9, with Gruber wet-lab assays held out for pure zero-shot evaluation) while preserving each domain's native chemical state, physical action space and evaluation semantics.}
\label{tab:reactionworld_adapters}
\begin{tabular}{@{}p{0.215\linewidth}p{0.225\linewidth}p{0.270\linewidth}p{0.215\linewidth}@{}}
\hline
Scale / interface (tasks) & Public observation & Native physical model / action space & Native outcome\\
\hline
Scale~I: Partial mechanisms (M-CSA; 1) & Partial drawing graph, residues and cofactors & Complete \textit{ElectronEvent} beam + Kirchhoff relay conservation ($K_{\mathrm{relay}}$) + MBR & Single-step Top-1/10, MRR\\
Scale~I: Site \& scope (EnzMap-Regio, EasIFA, BioCatSet1; 3) & Substrate, EC/reaction context and enzyme sequence & Shared enzymatic policy + Chem-RAG counterfactual refutation; zero-3D sequence active-site ensemble and product-kernel SVC & Exact Top-1, site F1, accuracy\\
Scale~II: Continuous kinetics (CatPred $K_m$/$k_{\mathrm{cat}}$/$K_i$, DLKcat, CataPro $K_m$/$k_{\mathrm{cat}}$, CatEff, Gleghorn; 8) & Enzyme sequence, substrate SMILES and mutation context & Whole-protein ProtT5+ESM-2 nonlinear residual ensembles and pocket features & $R^2$, RMSE, fold-error bands\\
Scale~II: Optimal biophysics \& bioreaction (EpHod, DeepET, BioRxn-Kin, BioRxn-Cof.; 4) & Sequence, reaction, mutant and assay metadata & Global electrostatic/thermal PLM ensembles; $\log_{10}$-median aggregation and input-only DOI-masked retrieval & $R^2$, MAE, $|\Delta\log_{10}|\le 0.5$, micro-F1\\
Scale~III: Specificity \& CYP isoforms (EnzymeCAGE, ESP, CYP2C19, 18-CYP; 4) & Enzyme sequence and substrate/reaction SMILES & Regime-switching matching (EnzymeCAGE); calibrated tree--neural stack (ESP); similarity-gated mixture of experts (CYP2C19, 18-CYP) & Matching AUROC, Macro-AUROC\\
Scale~III: Hierarchical \& open-set EC (ECREACT-EC, CARE-Easy/Hard, CLEAN, ReactZyme; 5) & Enzyme sequence or reaction SMILES & L2-normalized multi-homolog cosine retrieval (ECREACT-EC, CARE, ReactZyme); multi-way RRF + Smith--Waterman coverage (CLEAN) & EC Top-1, weighted F1, retrieval metric\\
Scale~IV: Metabolic \& environmental networks (Allchemy, MetXBioDB, EnzMap-P, ECREACT-P, Rhea-Fwd, RefTPS, EAWAG, Gruber; 8) & Parent/reactant state and biosystem/EC context & Grounded \textit{ElectronEvent} rollouts, documented donors and Macro Graph Navigator (Gruber zero-shot) & Exact Top-1/12 recall, micro-F1, author-protocol PR-AUC\\
Scale~IV: Gas-phase MS/MS (MSnLib; 1) & Precursor ion, adduct, polarity and collision energy & Task-native late-energy fragment model and variance-stabilized $\sqrt{I}$-space L2-normalized consensus (SPARC) & Precursor-excluded mean $\sqrt{I}$-cosine\\
\hline
\end{tabular}
\end{table}

\textbf{Executed-graph navigation and electron-level JEPA pretraining.} Solution-phase reaction-network domains (ECREACT, EnzymeMap, Rhea, MetXBioDB, EAWAG, RefTPS, Allchemy and zero-shot Gruber) execute conserved \textit{ElectronEvent} transitions $S_{t+1}=\mathcal{T}_\Gamma(S_t, E_t)$ (via symbolic transition operator $\mathcal{T}_\Gamma$) over an edge-aware Macro Graph Transformer Navigator operating strictly on the actually executed partial graph $G_t=(V_t, E_t^{\mathrm{exec}})$ with node embeddings $\mathbf{H}_t$. Candidate edge priority sums frozen Actor scores $s_{\mathrm{Actor}}(S_t, E_i)$ and graph-contextualized preferences $g_\psi^{\mathrm{cand}}(\mathbf{H}_t, E_i)$ to form $Q_\psi^{\mathrm{cand}}(G_t, E_i) = s_{\mathrm{Actor}}(S_t, E_i) + g_\psi^{\mathrm{cand}}(\mathbf{H}_t, E_i)$. On FIT replay buffer $\mathcal{R}$, candidate and frontier heads (unified logit $Q_\psi(x_e)$ for state--action entry $x_e$, retaining $s_{\mathrm{Actor}}$ on candidate edges) are updated via soft-label binary cross-entropy (logistic sigmoid $\sigma$) against discounted path returns $r_e = \max(y_e^{\mathrm{end}}, \max_{j:\,e\prec j,\,y_j^{\mathrm{end}}=1} \gamma^{d(e,j)})$, where $y_e^{\mathrm{end}}\in\{0,1\}$ indicates a source-supported endpoint, $e\prec j$ denotes executed precedence at step distance $d(e,j)$, and $\gamma$ is the path discount factor:
\begin{equation}
\mathcal{L}_{\mathrm{macro}}
= -\frac{1}{|\mathcal{R}|}\sum_{(x_e,r_e)\in\mathcal{R}}
\Big[r_e\log\sigma\big(Q_\psi(x_e)\big) + (1-r_e)\log\big(1-\sigma(Q_\psi(x_e))\big)\Big].
\label{eq:navigator_replay_loss}
\end{equation}
The underlying bond-aware Graph Transformer backbone \citep{wen2023crn,joung2025flower,xu2025rxngraphormer,joung2026reactionreview} links single-step reactivity to multi-step futures \citep{assran2023ijepa,hafner2025dreamerv3} by jointly optimizing autoregressive elementary-event negative log-likelihood $\mathcal{L}_{\mathrm{event}}$, one-step latent state-alignment contrastive loss $\mathcal{L}_{\mathrm{transition}}$ and multi-horizon contrastive prediction $\mathcal{L}_h$ over valid horizons $h\in\mathcal{H}_{\mathrm{valid}}$ against stop-gradient EMA target embeddings $f_{\bar{\theta}}(S_{t+h})$, with weighting coefficients $\alpha_1, \alpha_2$:
\begin{equation}
\mathcal{L}
= \mathcal{L}_{\mathrm{event}}
+ \alpha_1\,\mathcal{L}_{\mathrm{transition}}
+ \alpha_2\,\frac{1}{|\mathcal{H}_{\mathrm{valid}}|}\sum_{h\in\mathcal{H}_{\mathrm{valid}}}\mathcal{L}_h,
\label{eq:joint_loss}
\end{equation}
pretrained on bidirectional FlowER mechanistic trajectories and PMechDB elementary steps \citep{joung2025flower,tavakoli2024pmechdb} (complete attention, contrastive and inverse-step formulations in Supplementary Methods).

\textbf{Gas-phase tandem mass spectrometry (MSnLib).} Retaining the exact FIORA author split and precursor-excluded $\sqrt{I}$-cosine metric, ZYMA augments fragment attention with a low-rank late collision-energy residual, second-best bond-cut alternatives and two-branch variance-stabilized SPARC consensus: the task-native fragment spectrum and a max-normalized FIT analog-retrieval consensus spectrum (incorporating neutral-loss mirroring) are each precursor-masked and individually L2-normalized in $\sqrt{I}$ space, $\hat{\mathbf{u}}^{(m)} = \sqrt{\mathbf{I}^{(m)}} / \|\sqrt{\mathbf{I}^{(m)}}\|_2$ ($m\in\{1,2\}$), combined across mass bins with weights $w_m \ge 0$ ($\sum_m w_m = 1$), and squared back to intensity space:
\begin{equation}
\hat{I}_j = \left(\sum_{m=1}^{2} w_m\,\hat{u}_j^{(m)}\right)^{\!2}.
\label{eq:fisher_rao_sparc}
\end{equation}

\subsection*{Zero-leak external validation and mechanistic attribution protocols}

To evaluate frozen checkpoints beyond the 34 benchmarks without leakage, we assembled an external validation suite spanning five independent public repositories (HMDB, NIST23, MassBank, FDA DILI / 2024--2025 USPI approvals and BioLiP). Before scoring, all external small molecules were standardized in RDKit (salt-stripped, neutralized parent scaffolds) and hashed to canonical isomeric SMILES and 14-character connectivity-layer InChIKeys (InChIKey-14); any compound overlapping a FIT, VALID or TEST entry in the corresponding training archive was excluded from zero-leak strata while retaining full-catalog accounting.

\textbf{Parent-conditioned transformation-product suspect screening.} Across double-zero-leak parent--product queries (primarily $[\mathrm{M}+\mathrm{H}]^+$, with $[\mathrm{M}-\mathrm{H}]^-$ fallback on MassBank where positive-mode spectra are absent) evaluated against in-catalog $\pm 10\text{ ppm}$ isobaric decoys using 1-Da binned precursor-excluded $\sqrt{I}$-cosine similarity, ZYMA Joint scores each candidate $c$ by combining spectral similarity with a symmetric reaction-network reachability bonus over candidate rank $r_{\mathrm{rxn}}(c)$ within the reachable candidate set $\mathcal{R}_{\mathrm{reach}}$ (weighted by $\lambda_{\mathrm{rxn}}$; zero when unreached, yielding clean fallback to $\mathrm{MS}^2$-only; Supplementary Table~S14):
\begin{equation}
S_{\mathrm{joint}}(c) = \cos_{\sqrt{I}}(c) + \frac{\lambda_{\mathrm{rxn}}}{\sqrt{r_{\mathrm{rxn}}(c)}}\,\mathbb{1}\!\left[c \in \mathcal{R}_{\mathrm{reach}}\right].
\label{eq:tp_msms_joint}
\end{equation}

\textbf{Zero-3D structural controls and wet-lab extremophile validation.} Valid BioLiP enzyme--ligand crystals were stratified by exact BLOSUM62 global sequence identity against all EasIFA training sequences ($<30\%$ orphans, $30\text{--}50\%$ remote, $>50\%$ homologs) and benchmarked on a balanced stratified cohort against a frozen protein-language-model site negative-entropy evolutionary conservation null, $C_i = \log 20 - H(p_{\mathrm{MLM}}(\cdot \mid s_{\setminus i}))$, where $p_{\mathrm{MLM}}(\cdot \mid s_{\setminus i})$ is the masked-residue amino-acid distribution at position $i$ and $H(\cdot)$ is its natural-logarithm Shannon entropy (Supplementary Table~S13). To avoid predicted-versus-predicted circularity in extremophile electrostatics, valid BioLiP crystals were matched directly to experimental wet-lab BRENDA/EpHod $\mathrm{pH}_{\mathrm{opt}}$ measurements (Supplementary Note~20 and Table~S24), comparing near-pocket ($<6\text{ \AA}$) versus distal ($>12\text{ \AA}$) pH-7 formal net-charge shifts ($(\mathrm{K}+\mathrm{R})-(\mathrm{D}+\mathrm{E})$) between wet-lab alkaliphiles ($\mathrm{pH}_{\mathrm{opt}}>8.5$) and acidophiles ($\mathrm{pH}_{\mathrm{opt}}<5.5$) via two-sided Mann--Whitney $U$ tests alongside double-zero-leak orphan pocket AUROC.

\textbf{Metabolome pharmacophore deconvolution and clinical audit.} Across HMDB metabolites and zero-leak FDA drugs, fixed canonical SMARTS alerts were evaluated via two-sided Mann--Whitney $U$ tests, quartile clinical DILI odds ratios and Spearman rank correlation. To disentangle bulk physicochemical confounding from local pharmacophore effects, predicted CYP2C19 probabilities were regressed via ordinary least squares on bulk lipophilicity, molecular weight and topological polar surface area alongside 15 SMARTS-corrected pharmacophore indicators $\mathbb{1}_{\mathrm{alert},j}$ (separating phenols from catechols/hydroquinones; effect coefficients $\delta_j$ with Benjamini--Hochberg FDR correction; Supplementary Table~S25, Panel~B, and Supplementary Fig.~S5g,h):
\begin{equation}
P_{\mathrm{CYP2C19}} = \beta_0 + \beta_1\,\mathrm{LogP} + \beta_2\,\mathrm{MW} + \beta_3\,\mathrm{TPSA} + \sum_{j=1}^{15}\delta_j\,\mathbb{1}_{\mathrm{alert},j} + \varepsilon.
\label{eq:hmdb_ols}
\end{equation}
Retrospective 2024--2025 FDA small-molecule approvals were audited against official US Prescribing Information (Sections~7 and~12.3) alongside negative-control checks against generic Section~5 hepatotoxicity warnings and NIH LiverTox categories (Supplementary Note~20 and Table~S23).

\subsection*{Benchmark provenance, statistical uncertainty and reproducibility}

All 34 enzymatic benchmarks are pinned to immutable public releases with explicit overlap quarantine and membership provenance \citep{steiner2024dataset,duan2025reactot,tuo2026molgen} (Appendix Table~\ref{tab:reactionworld_sources} and Supplementary Table~S1), keeping source inclusion distinct from split membership and retaining unsupported inputs in source denominators. Evaluation follows established chemical machine-learning standards \citep{bender2022evaluation,toniato2021noise,wigh2024orderly,neves2026bh,das2026cncouplings,bensberg2024uncertainty}, isolating FIT training, VALID promotion and single-pass post-freeze evaluation on locked TEST cohorts with checksum-verified frozen predictions. Uncertainty intervals use paired bootstrap resampling over source or compound groups ($10{,}000$ replicates, $95\%$ confidence intervals). Exact model versions, hyperparameter configurations, architectural model cards and full audited compute ledgers across all autonomous evolution episodes are archived in Supplementary Tables~S1, S18 and~S20 and the versioned code repository.

\section*{Data availability}
All $34$ enzymatic benchmarks and $5$ external validation repositories are drawn from publicly available, version-pinned releases listed in Table~\ref{tab:reactionworld_sources} and Supplementary Table~S1, including ECREACT 1.0 \citep{probst2022ecreact}, EnzymeMap v2 (\href{https://doi.org/10.5281/zenodo.8254726}{Zenodo 8254726}) \citep{heid2023enzymemap}, M-CSA \citep{ribeiro2018mcsa}, EasIFA \citep{wang2024easifa}, BioCatSet1 \citep{narayan2025biocatset}, CatPred \citep{boorla2025catpred}, CataPro \citep{wang2025catapro}, DLKcat \citep{li2022dlkcat}, DeepET \citep{li2022deepet}, EpHod \citep{gado2025ephod}, EnzymeCAGE \citep{liu2026enzymecage}, ESP \citep{kroll2023esp}, CLEAN \citep{yu2023clean}, CARE \citep{yang2024care}, ReactZyme \citep{hua2024reactzyme}, TDC CYP2C19\_Veith, MetXBioDB (\href{https://doi.org/10.5281/zenodo.8068319}{NORMAN-SLE-S73}) \citep{djoumboufeunang2019biotransformer}, EAWAG-BBD/enviPath (NORMAN S121) \citep{hafner2024envipath}, RefTPS (NORMAN S74) \citep{mayahi2026fairtps}, Allchemy \citep{szymkuc2024multicomponent}, MSnLib \citep{brungs2025msnlib}, Rhea, Gruber wet-lab assays \citep{gruber2026}, and external HMDB, MassBank, FDA DILI and BioLiP repositories (with NIST23 available from NIST under its standard commercial license). Complete split manifests, deduplication hashes and evaluation receipts are archived in the project repository.

\section*{Code availability}
The open-source \href{https://github.com/wangyu-sd/ZYMA}{ZYMA public release repository} (MIT license) provides the core Popperian minimax falsification engine and dual-channel memory ($\mathcal{M}_P \times \mathcal{M}_F$), the three-layer programmatic blind-test isolation firewall, the zero-parameter Kirchhoff relay-atom conservation verifier, the counterfactual offline replay engine, the InChIKey-14 zero-leak external deduplication verifier, the precursor-excluded $\sqrt{I}$-cosine/SPARC mass-spectrometric scoring utilities, a command-line interface and DeepSeek/OpenAI-compatible agent harness, an agent skill specification, local Docker deployment files, the complete 34-benchmark Gen~832 and 32-workspace counterfactual replay ledgers, and Source Data workbooks for Figs.~2--5. Full downstream model training pipelines and frozen multi-gigabyte model checkpoints will be archived on Zenodo and Hugging Face Hub upon publication.

\section*{Acknowledgements}
This work was supported by the Guangdong Provincial Key Laboratory of AI for Science (Grant No.~2026B12120100033), the Shenzhen KQTD Program (No.~20240729102051063) and the Guangdong Grants (Grant No.~2023ZT10X075). We thank Peking University Shenzhen Graduate School for institutional and high-performance computing support. We are also deeply grateful to the curators and open-science communities maintaining the public enzymatic, mechanistic, toxicological and mass-spectrometric repositories that made this multi-scale benchmark and zero-leak external validation possible, including M-CSA, EnzymeMap, ECREACT, Rhea, BRENDA, CatPred, CataPro, DLKcat, DeepET, EpHod, EasIFA, BioCatSet1, EnzymeCAGE, ESP, CARE, CLEAN, ReactZyme, TDC, Allchemy, MetXBioDB, EAWAG-BBD/enviPath, RefTPS, NORMAN-SLE, MSnLib/FIORA, HMDB, BioLiP, NIST23 and MassBank.

\section*{Author contributions}
Y.W. conceived the study, designed the conservation-grounded world model and Popperian autonomous discovery framework, executed the multi-scale benchmark and external validation experiments, and drafted the manuscript. H.L., G.Z., J.Z., L.L., S.P. and Yutian Liu contributed to data curation, model benchmarking, mechanistic analysis, visualization and critical revision of the manuscript. Li Yuan, Yuyang Liu and Y.T. supervised the project, guided the scientific framing and statistical validation, and revised the manuscript. All authors read and approved the final manuscript.

\section*{Competing interests}
The authors declare no competing interests.

\bibliographystyle{unsrtnat}
\bibliography{references}

\clearpage
\section*{Extended Data}
\vspace{-0.35em}
\begin{figure*}[!htbp]
\centering
\includegraphics[width=\textwidth,height=0.455\textheight,keepaspectratio]{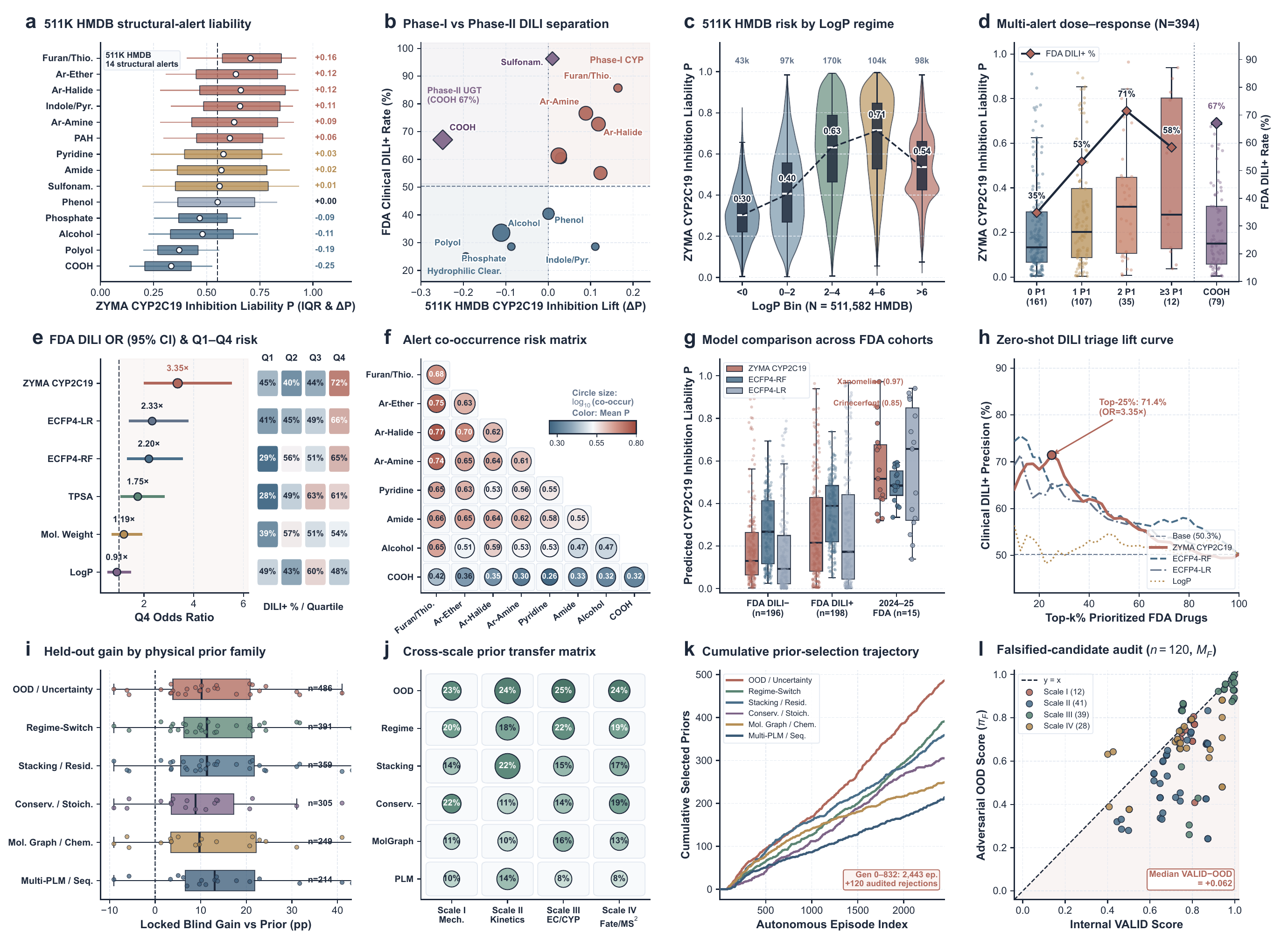}
\caption*{\textbf{Extended Data Fig.~1 | Mechanistic toxicology profiling across HMDB metabolites, FDA drugs and autonomous discovery episodes.} Panels \textbf{a}--\textbf{d} evaluate how ZYMA's CYP2C19 predictions align with established medicinal-chemistry toxicology across $511{,}582$ HMDB human metabolites and $394$ zero-leak FDA drugs; \textbf{e}--\textbf{h} benchmark zero-toxicity-label clinical DILI enrichment against molecular-fingerprint and physicochemical baselines; \textbf{i}--\textbf{l} audit autonomous prior selection and Popperian falsification across all $34$ benchmarks. \textbf{a}, Mean CYP2C19 liability shifts ($\Delta P$, defined as the mean score difference between alert carriers and non-carriers) and horizontal interquartile-range (IQR) boxplots across $14$ canonical medicinal-chemistry structural alerts in $511{,}582$ HMDB metabolites. Phase-I oxidative alerts such as furans/thiophenes, aromatic ethers and aryl halides shift strongly upward, whereas polar clearance motifs such as carboxylic acids and polyols shift strongly downward, consistent with their reduced affinity for the lipophilic CYP2C19 active site. \textbf{b}, Phase-I versus Phase-II stratification plotting each motif's HMDB CYP2C19 lift against its empirical clinical DILI+ incidence in zero-leak FDA drugs ($N=394$). Phase-I oxidative alerts cluster in the upper-right quadrant (elevated CYP2C19 probability and high clinical hepatotoxicity), hydrophilic motifs occupy the lower-left low-risk quadrant, and non-CYP hepatotoxicants such as carboxylic acids and sulfonamides separate into the upper-left quadrant by retaining high clinical DILI+ rates despite low CYP2C19 scores. \textbf{c}, HMDB CYP2C19 score distributions across five $\mathrm{LogP}$ intervals ($N=511{,}582$), demonstrating a smooth, monotonic rise in predicted CYP2C19 interaction probability as molecular lipophilicity increases across physiological chemical space. \textbf{d}, Cumulative structural-alert dose--response in zero-leak FDA drugs ($N=394$), comparing ZYMA CYP2C19 scores and empirical DILI+ rates across drugs carrying $0$, $1$, $2$ or $\ge 3$ Phase-I alerts versus carboxylic-acid carriers. Predicted CYP2C19 liability and observed clinical hepatotoxicity rise in lockstep with Phase-I alert burden, whereas carboxylic-acid drugs remain near baseline CYP2C19 probability, reflecting their predominantly acyl-glucuronide rather than CYP2C19 clearance route. \textbf{e}, Top-quartile clinical DILI+ odds ratios (with $95\%$ confidence intervals) and Q1--Q4 calibration tiles comparing ZYMA CYP2C19 ($\mathrm{OR}=3.35\times$, two-sided Fisher $p=8.3\times 10^{-7}$) against FIT-trained fingerprint models (ECFP4-LR and ECFP4-RF) and bulk physicochemical descriptors ($\mathrm{TPSA}$, $\mathrm{MW}$ and $\mathrm{LogP}$). Without seeing any toxicity labels during training, the mechanistic CYP2C19 model achieves stronger top-quartile clinical DILI enrichment and cleaner quartile calibration than both supervised fingerprint surrogates and simple lipophilicity filters. \textbf{f}, Co-occurrence matrix across the top eight structural alerts ($10{,}409$ RDKit-matched molecules; bubble area encodes $\log_{10}$ pair count and colour encodes mean CYP2C19 score), highlighting elevated interaction scores when aromatic oxidative motifs co-occur on the same scaffold. \textbf{g}, Grouped score distributions for ZYMA CYP2C19, ECFP4-RF and ECFP4-LR across FDA DILI$-$ ($n=196$), FDA DILI+ ($n=198$) and retrospective 2024--2025 FDA drug approvals ($n=15$). ZYMA maintains clear separation between DILI$-$ and DILI+ cohorts and assigns high scores to newly approved CYP2C19-flagged drugs such as xanomeline and crinecerfont. \textbf{h}, Zero-toxicity-label DILI enrichment lift curves across screening cutoffs comparing ZYMA CYP2C19 (Top-25\% precision $71.4\%$ vs $50.3\%$ cohort base rate) against fingerprint baselines and $\mathrm{LogP}$, showing sustained precision gains across the highest-priority screening quantiles. \textbf{i}, Held-out blind-test gain distributions across all $34$ benchmarks stratified by six selected physical and algorithmic prior families ($2{,}443$ episodes), confirming that performance improvements derive from multiple complementary inductive biases rather than a single heuristic. \textbf{j}, Cross-scale prior selection matrix ($6$ prior families $\times$ $4$ physical scales), illustrating how the autonomous search allocates different structural, evolutionary and chemical priors to distinct physical regimes instead of applying a uniform architecture. \textbf{k}, Cumulative prior selection trajectories across $2{,}443$ episodes plotted alongside the initial $n=120$ logged $\mathcal{M}_F$ rejections (a subset of $240$ archived rejections), showing how negative memory accumulates continuously alongside promoted hypotheses to prevent repeated exploration of failed designs. \textbf{l}, Paired Popperian falsifier audit on the initial $n=120$ rejections comparing internal VALID scores against adversarial OOD ($\pi_F$) scores across Scales~I--IV (median gap $+0.062$), showing that rejected candidates systematically inflate internal validation relative to out-of-distribution generalization.}
\label{fig:ed1_mechanism}
\end{figure*}

\begin{figure*}[p]
\centering
\includegraphics[width=\textwidth,height=0.58\textheight,keepaspectratio]{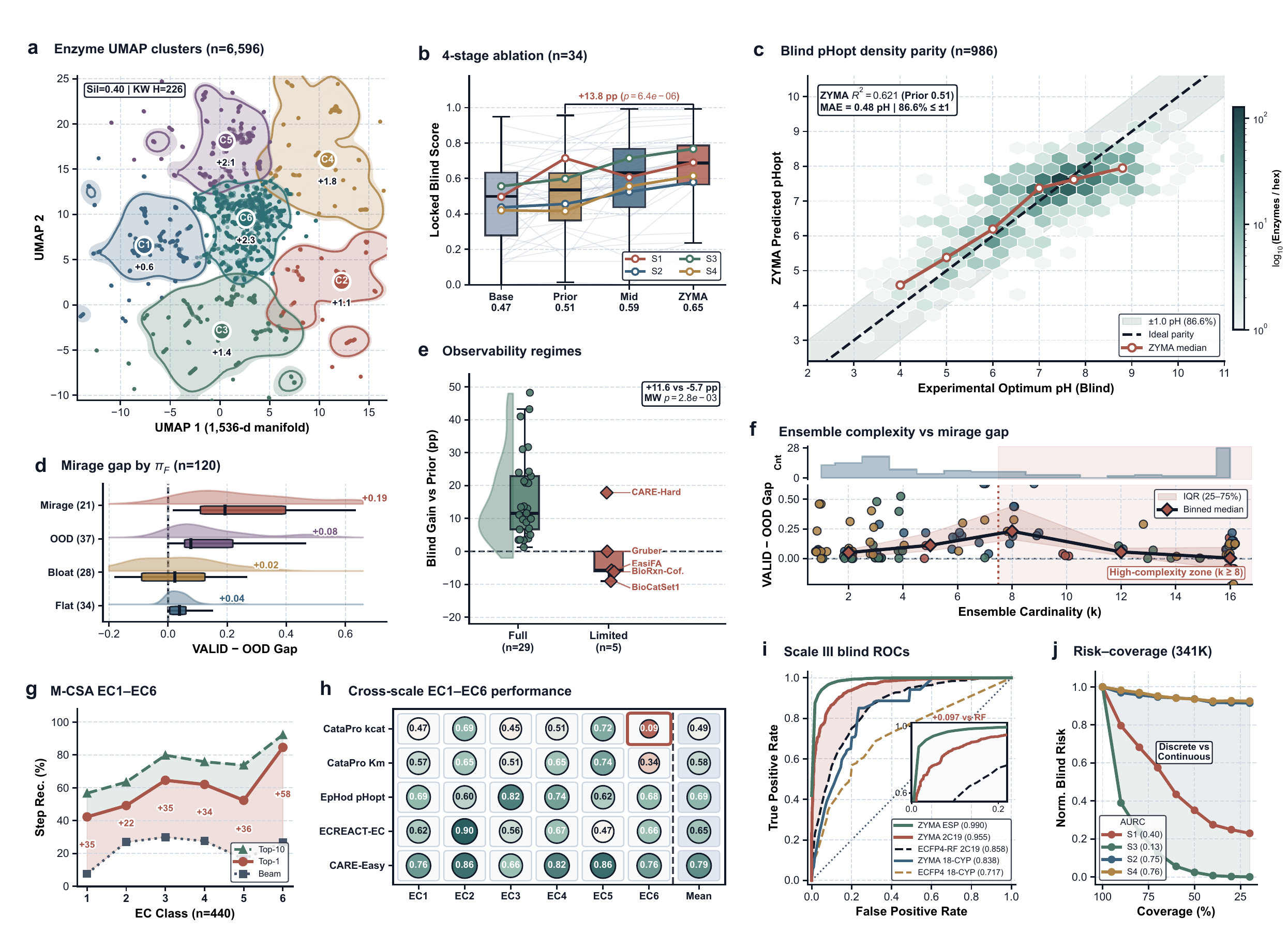}
\caption*{\textbf{Extended Data Fig.~2 | Latent enzyme clustering, Popperian falsification mechanics and cross-scale baseline controls.} Panels \textbf{a}--\textbf{c} inspect latent enzyme organization, staged cross-scale ablation and biophysical parity; \textbf{d}--\textbf{f} dissect Popperian rejection triggers, pre-rescue observability limits and ensemble complexity; \textbf{g}--\textbf{j} evaluate cross-scale performance and selective-prediction calibration. \textbf{a}, Two-dimensional UMAP projection of $6{,}596$ enzyme embeddings ($1{,}536$-d representations from the Gleghorn turnover cohort) overlaid with 2D Gaussian density contours partitioning six unsupervised clusters (C1--C6; $\mathrm{Silhouette}=0.40$, Kruskal--Wallis $H=226$). Although no cluster labels are provided during training, the six clusters order monotonically by median catalytic activity, indicating that the learned representation organizes enzymes along an intrinsic functional turnover gradient. \textbf{b}, Four-stage retrospective ablation across all $34$ held-out benchmarks tracking paired task trajectories (grey lines), stage boxplots and scale-specific curves from Base and Prior Best through Mid-Stage Physics to Full ZYMA (paired Wilcoxon $p=6.4\times 10^{-6}$). Performance improves consistently across stages and physical scales, confirming that gains reflect cumulative physical and algorithmic refinement rather than isolated benchmark tuning. \textbf{c}, Log-scaled hexagonal density parity plot on locked EpHod $\mathrm{pH}_{\mathrm{opt}}$ ($n=986$) showing the $\pm 1.0\text{ pH}$ tolerance band ($86.6\%$ within band), identity diagonal and binned ZYMA median curve ($R^2=0.621$ vs $0.51$ published baseline). Predictions follow the identity line closely across the physiological pH range, with residual spread widening primarily at sparse acidic and alkaline extremes. \textbf{d}, Distributions of $\mathrm{VALID}-\mathrm{OOD}$ gaps across the initial $n=120$ logged $\pi_F$ rejections (a subset of $240$ archived rejections) stratified by trigger mode: Validation Mirage, OOD Drop, Ensemble Bloat ($k\ge 8$ diagnostic zone) and Flat/Zero-Gain. This decomposition separates severe validation overfitting (large positive gaps) from over-parameterized ensembles that add complexity without improving out-of-distribution generalization. \textbf{e}, Pre-rescue observability comparison contrasting full-observability benchmarks ($n=29$, median blind gain $+9.9\text{ pp}$) against initially information-limited tasks ($n=5$: CARE-Hard, Gruber, EasIFA, BioCatSet1 and BioRxn-Cof.; median $-5.9\text{ pp}$, one-sided Mann--Whitney $p=1.8\times 10^{-3}$). Once missing structural or cofactor context was restored, EasIFA and BioRxn-Cof.\ recovered above their respective baselines, demonstrating that initial shortfalls were driven by input observability rather than model capacity. \textbf{f}, Ensemble size ($n_{\mathrm{members}}$) versus $\mathrm{VALID}-\mathrm{OOD}$ gap across the initial $n=120$ rejected candidates, paired with a top complexity histogram, binned median curve, IQR ribbon and $k\ge 8$ diagnostic zone, illustrating how unchecked ensembling erodes out-of-distribution reliability and motivating the linear MDL complexity penalty. \textbf{g}, Scale~I M-CSA single-step mechanism recovery ($n=440$) across EC1--EC6 comparing ZYMA Top-10 and Top-1 predictions against raw beam decoding, confirming that electron-conservation constraints yield uniform single-step recovery gains across all six enzyme classes. \textbf{h}, Five-task by EC1--EC6 bubble matrix comparing CataPro $k_{\mathrm{cat}}$, CataPro $K_m$, EpHod $\mathrm{pH}_{\mathrm{opt}}$, ECREACT-EC and CARE-Easy. While accuracy remains high across most enzyme classes and tasks, EC6 ligases exhibit a pronounced $k_{\mathrm{cat}}$ ceiling ($r=0.09$), consistent with their multi-substrate ATP-coupled kinetics. \textbf{i}, Scale~III blind ROC curves comparing ZYMA ESP, CYP2C19 and 18-CYP against FIT-trained ECFP4 baselines, with a low-FPR inset ($\mathrm{FPR}\le 0.22$) highlighting strong early-enrichment discrimination where virtual screening operates. \textbf{j}, Four-scale normalized risk--coverage curves across $N=341{,}726$ locked blind predictions, showing steep error reduction under selective abstention for discrete classification and mechanism tasks (Scales~I and~III) compared with flatter risk profiles on noisy continuous kinetics and multi-step pathways (Scales~II and~IV).}
\label{fig:ed2_popperian}
\end{figure*}

\begin{figure*}[p]
\centering
\includegraphics[width=\textwidth,height=0.58\textheight,keepaspectratio]{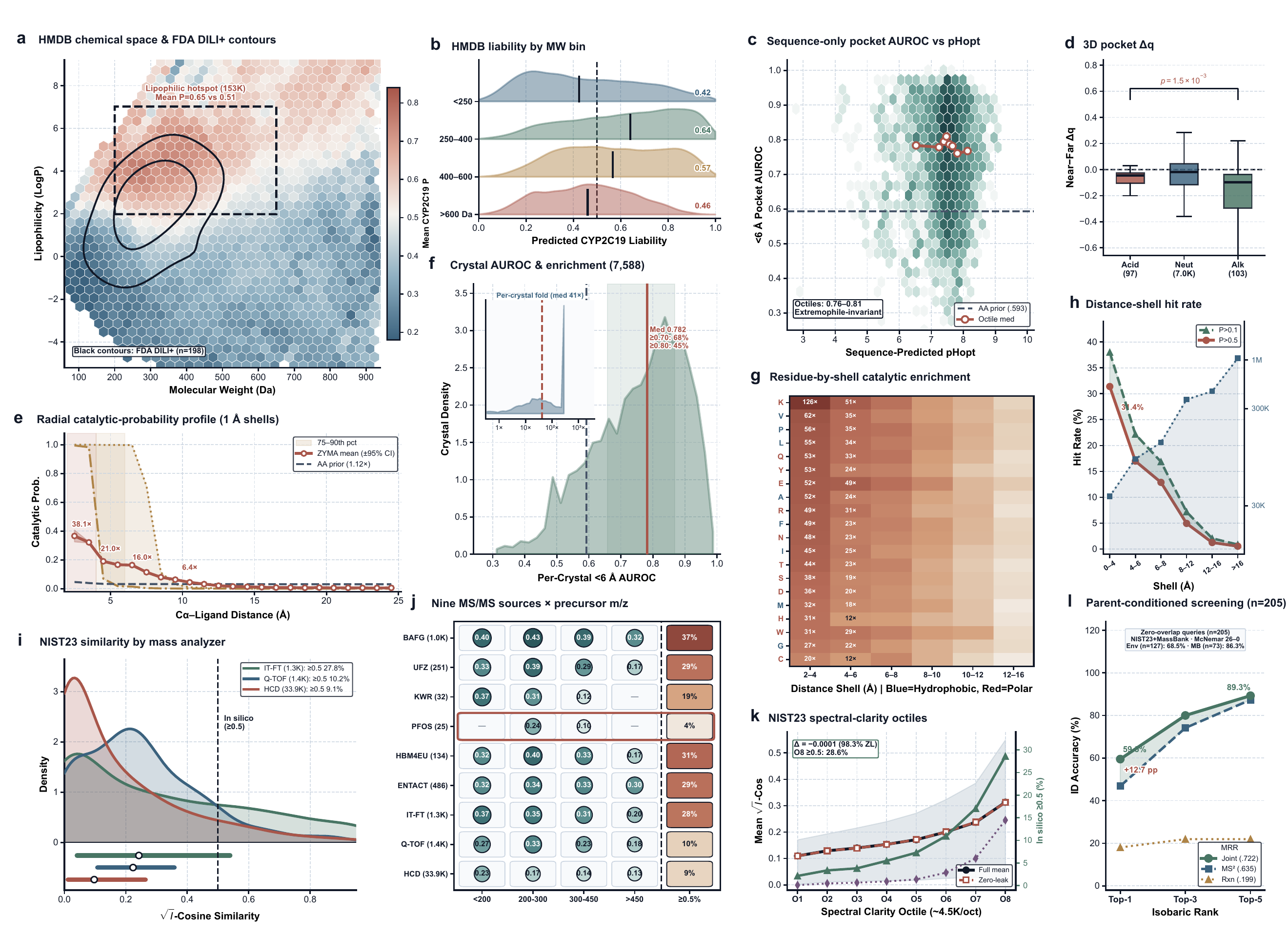}
\caption*{\textbf{Extended Data Fig.~3 | Zero-3D BioLiP structural controls, HMDB chemical space and external MS/MS error boundaries.} Panels \textbf{a}--\textbf{b} map CYP2C19 liability across HMDB chemical space; \textbf{c}--\textbf{h} test zero-3D active-pocket localization and local electrostatics across $2.83\text{M}$ BioLiP residues; \textbf{i}--\textbf{l} quantify external MS/MS instrument boundaries and parent-conditioned suspect screening. \textbf{a}, Hexagonal mean CYP2C19 probability map of $511{,}582$ HMDB metabolites in $\mathrm{MW}$--$\mathrm{LogP}$ space overlaid with clinical FDA DILI+ kernel-density contours ($n=198$, black lines). Clinical hepatotoxicants concentrate inside the lipophilic hotspot (dashed box), where predicted CYP2C19 interaction probabilities are markedly elevated relative to polar regions of the human metabolome. \textbf{b}, HMDB CYP2C19 probability ridge distributions across four molecular-weight intervals ($<250$ to $>600\text{ Da}$), showing peak interaction probabilities in the drug-like $250\text{--}600\text{ Da}$ range and lower scores for both low-mass primary metabolites and bulky polar conjugates. \textbf{c}, Log-scaled hexagonal density plot of $7{,}223$ BioLiP crystals comparing sequence-predicted $\mathrm{pH}_{\mathrm{opt}}$ against $<6\text{ \AA}$ active-pocket AUROC. Octile medians remain consistently above the amino-acid frequency prior ($0.593$) across the full pH range, demonstrating that sequence-only pocket localization holds for acidophilic and alkaliphilic enzymes alike. \textbf{d}, Near-pocket ($<6\text{ \AA}$) minus distal ($>12\text{ \AA}$) 3D net-charge shift ($\Delta q$) across sequence-predicted acidophilic ($n=97$), neutral ($n=7{,}023$) and alkaliphilic ($n=103$) crystals (two-sided Mann--Whitney $p=1.5\times 10^{-3}$). The systematic divergence in local pocket charge confirms that sequence-level $\mathrm{pH}_{\mathrm{opt}}$ predictions reflect localized ionizable-residue remodeling around the catalytic site rather than global surface composition. \textbf{e}, One-angstrom radial decay profile across $2{,}829{,}047$ BioLiP residues showing ZYMA mean probability ($\pm 95\%$ CI), $75\text{--}90\text{th}$ percentile ribbon and the amino-acid prior. Predicted catalytic scores decay monotonically with distance from the bound ligand, peaking at $38.1\times$ enrichment within $4\text{ \AA}$ and returning toward baseline beyond $12\text{ \AA}$. \textbf{f}, Per-crystal $<6\text{ \AA}$ pocket AUROC distribution across $N=7{,}588$ valid crystals (median $0.782$ vs prior $0.593$) with a $\log_{10}$ fold-enrichment inset (median $41.3\times$), confirming that zero-3D pocket recovery generalizes across diverse enzyme folds rather than a small subset of templates. \textbf{g}, Amino-acid by distance-shell ($2\text{--}4$ to $12\text{--}16\text{ \AA}$; $2.83\text{M}$ residues) $\log_{10}$ fold-enrichment heatmap. Both polar catalytic side chains (red labels) and hydrophobic pocket-lining residues (blue labels) exhibit strong enrichment within $6\text{ \AA}$, verifying that sequence-only predictions infer 3D microenvironmental context rather than memorizing residue identity alone. \textbf{h}, Dual-axis distance-shell profile pairing prediction hit rates ($P>0.5$ and $P>0.1$) with $\log_{10}$ residue counts, showing that high-confidence predictions remain concentrated in the inner ligand-contact shells despite the orders-of-magnitude excess of distal surface residues. \textbf{i}, NIST23 ($n=36{,}586$) instrument-stratified $\sqrt{I}$-cosine density curves and IQR strips comparing resonant ion-trap fragmentation (IT-FT, $n=1{,}283$) against beam-type Q-TOF ($n=1{,}417$) and HCD ($n=33{,}886$), reflecting closer correspondence between single-step cleavage models and low-energy resonant CID spectra. \textbf{j}, Source-by-$m/z$ bubble matrix across six MassBank cohorts and three NIST23 instruments ($38{,}535$ compounds) with a $\ge 0.5$ match summary column, detailing mass-dependent spectral accuracy and isolating perfluorinated PFOS (red frame) as a clear chemical-domain boundary. \textbf{k}, NIST23 clarity-octile scaling comparing full-catalog and zero-leak ($98.3\%$) means alongside $\ge 0.5$ and $\ge 0.7$ match rates, showing monotonic gains with spectral clarity and negligible overlap leakage between training and external catalogs. \textbf{l}, Double-zero-leak parent-conditioned suspect screening ($n=205$ queries across $37{,}752$ NIST23+MassBank compounds): integrating reaction-network feasibility with $\mathrm{MS}^2$ scoring in ZYMA Joint (Top-1 $59.5\%$, $\mathrm{MRR}=0.722$) substantially outperforms $\mathrm{MS}^2$-only ($46.8\%$, McNemar $26\text{--}0$, $p=3.0\times 10^{-8}$) and reaction-only ($\mathrm{MRR}=0.199$) while preserving zero regressions across all evaluated queries.}
\label{fig:ed3_massive_external}
\end{figure*}

\begin{figure*}[p]
\centering
\includegraphics[width=\textwidth,height=0.55\textheight,keepaspectratio]{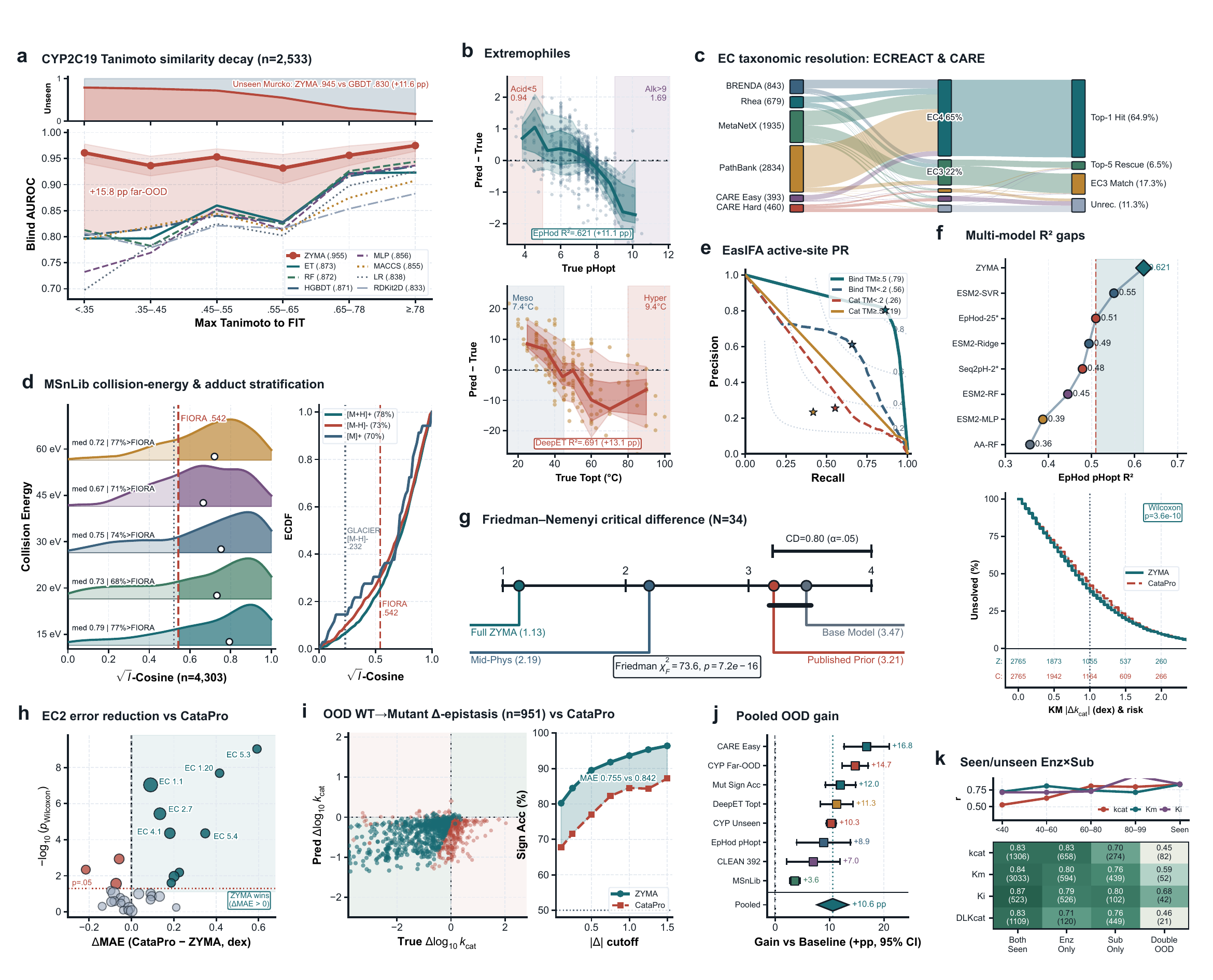}
\caption*{\textbf{Extended Data Fig.~4 | Multi-baseline out-of-distribution tests, mutational epistasis and cross-scale meta-analysis.} Panels \textbf{a}--\textbf{e} stress-test out-of-distribution generalization across chemical similarity, biophysical extremes, unseen EC classes, collision energies and novel protein folds; \textbf{f}--\textbf{i} benchmark biophysics baselines, EC2 subfamilies and mutational epistasis; \textbf{j}--\textbf{k} present cross-scale meta-analysis and seen/unseen matrix controls. \textbf{a}, CYP2C19 blind AUROC ($n=2{,}533$) across six maximum Tanimoto-to-FIT similarity bins comparing ZYMA ($0.955$) against seven FIT-trained fingerprint and descriptor baselines, paired with a top unseen-Murcko-scaffold strip. Whereas fingerprint models degrade rapidly on chemically distant scaffolds, ZYMA's relative margin widens as similarity decreases, reaching $+15.8\text{ pp}$ below Tanimoto $0.35$. \textbf{b}, Rolling residual quantile bands ($10\text{--}90\text{th}$ and $25\text{--}75\text{th}$ percentiles plus median spline) on locked EpHod $\mathrm{pH}_{\mathrm{opt}}$ ($n=986$, $R^2=0.621$) and DeepET $T_{\mathrm{opt}}$ ($n=185$, $R^2=0.691$). Central predictions remain well centred around zero error across mesophilic and neutral regimes, while uncertainty bands widen appropriately in sparsely sampled extremophilic tails. \textbf{c}, Three-stage EC taxonomic resolution alluvial flow across $7{,}144$ blind reactions spanning ECREACT, CARE-Easy and CARE-Hard ($100\%$ unseen ECs), tracing how exact fourth-digit EC hits and near-miss third-digit predictions propagate into top-ranked candidate recovery. \textbf{d}, MSnLib ($n=4{,}303$ validation) five-collision-energy ($15\text{--}60\text{ eV}$) $\sqrt{I}$-cosine density ridges and multi-adduct empirical CDFs comparing ZYMA against FIORA and GLACIER across protonated, deprotonated and radical-cation ionization modes, confirming consistent spectral fidelity across fragmentation energies and adduct chemistries. \textbf{e}, Sequence-only EasIFA precision--recall curves ($n=892$ proteins) overlaid with Iso-F1 contours and stratified by binding versus catalytic sites across fold-conserved ($\mathrm{TM}\ge 0.5$) and fold-novel ($\mathrm{TM}<0.2$) regimes. Although binding-site recall declines on novel folds, catalytic-site precision remains comparatively resilient, reflecting conserved active-site sequence motifs. \textbf{f}, Top, EpHod $\mathrm{pH}_{\mathrm{opt}}$ $R^2$ comparing ZYMA against FIT-trained ESM-2 650M models, amino-acid baselines and published methods. Bottom, Kaplan--Meier error survival curves $P(|\Delta\log_{10} k_{\mathrm{cat}}|>\tau)$ on $<40\%$ sequence-identity $k_{\mathrm{cat}}$ ($n=2{,}765$), showing consistently lower large-error tail probabilities for ZYMA than official CataPro (two-sided paired Wilcoxon $p=3.6\times 10^{-10}$). \textbf{g}, Friedman--Nemenyi critical-difference diagram across all $N=34$ held-out benchmarks ($\chi^2_F=73.6$, $p=7.2\times 10^{-16}$, Full ZYMA average rank $1.13$; Supplementary Figs.~S4c and~S6b), establishing statistically significant ranking separation over earlier ablation stages. \textbf{h}, Paired volcano plot across $31$ EC2 catalytic subfamilies ($n=2{,}765$ $<40\%$ OOD $k_{\mathrm{cat}}$) plotting $\Delta\mathrm{MAE}=\mathrm{MAE}_{\mathrm{CataPro}}-\mathrm{MAE}_{\mathrm{ZYMA}}$ against $-\log_{10}(p_{\mathrm{Wilcoxon}})$. Statistically significant error reductions span isomerase, oxidoreductase, transferase and lyase subfamilies alike, confirming that aggregate gains are not driven by a single over-represented enzyme family. \textbf{i}, Paired wild-type-to-mutant $\Delta\log_{10} k_{\mathrm{cat}}$ scatter across $n=951$ $<40\%$ OOD pairs (circles: single-point, diamonds: multi-point; ZYMA $\mathrm{MAE}=0.755$ vs CataPro $0.842$) and sign-accuracy curves versus $|\Delta_{\mathrm{true}}|$. Because evolutionary sequence embeddings predominantly reflect purifying selection, ZYMA identifies deleterious mutations with high sensitivity but exhibits low recall on rare gain-of-function variants, defining a clear boundary for zero-shot protein engineering. \textbf{j}, Meta-analysis forest plot of blind-test gains ($+\text{pp}$, $95\%$ CIs) across eight OOD and published or reference baseline strata (pooled mean $+10.6\text{ pp}$), showing positive pooled improvements across every evaluation regime. \textbf{k}, Four-task by four-quadrant seen/unseen enzyme--substrate generalization matrix ($n=9{,}330$ across CatPred $k_{\mathrm{cat}}$, $K_m$, $K_i$ and DLKcat) paired with a top homology-decay ribbon, quantifying how kinetic accuracy degrades smoothly as enzyme sequence identity drops and when both enzyme and substrate are unseen.}
\label{fig:ed4_ml_diagnostics}
\end{figure*}

\begin{figure*}[p]
\centering
\includegraphics[width=\textwidth,height=0.60\textheight,keepaspectratio]{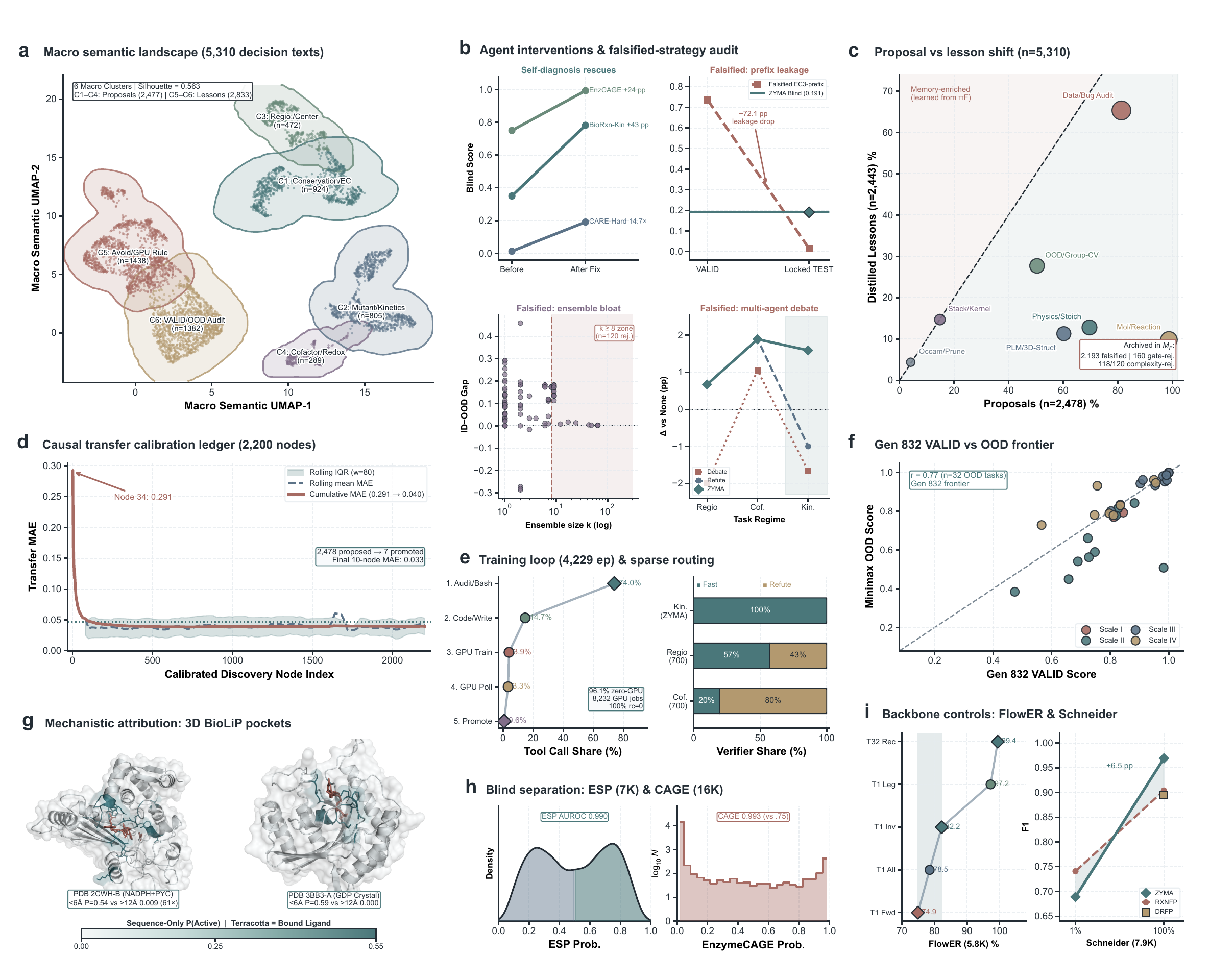}
\caption*{\textbf{Extended Data Fig.~5 | Autonomous decision logs, rejected failure modes, iterative optimization and electron-level backbone controls.} Panels \textbf{a}--\textbf{c} audit autonomous decision logs, self-diagnosis rescues and rejected failure modes; \textbf{d}--\textbf{f} track transfer calibration, CPU-first compute allocation and Pareto model selection; \textbf{g}--\textbf{i} provide structural, probability-calibration and electron-level backbone controls. \textbf{a}, Two-dimensional UMAP clustering of $5{,}310$ autonomous decision records ($2{,}477$ active proposals and $2{,}833$ archived memory entries; $\mathrm{Silhouette}=0.563$). Embeddings separate cleanly into four biochemical hypothesis clusters (C1--C4, covering conservation, kinetics, regioselectivity and cofactors) and two operational memory clusters (C5--C6, covering failure avoidance and VALID/OOD auditing). \textbf{b}, Four-panel intervention and failure-mode audit: autonomous self-diagnosis rescues on BioRxn-Kin, EnzymeCAGE and CARE-Hard after fixing unit parsing, sequence truncation and open-set leakage (top left); EC3-prefix leakage versus open-set recovery on CARE-Hard (top right); ensemble size versus $\mathrm{ID}-\mathrm{OOD}$ gap across $118/120$ logged rejections flagged under $k\ge 8$ linear MDL gating (bottom left); and free-text multi-agent debate versus task-aware $\log_{10}$-median routing on continuous kinetics, where numerical aggregation avoids verbal drift (bottom right). \textbf{c}, Corpus-term prevalence across $n=5{,}310$ records comparing active proposals against archived memory lessons alongside total rejection counts. Whereas initial proposals focus heavily on physics and sequence representations, archived lessons shift markedly toward data auditing, group cross-validation and regularized stacking as falsified runs accumulate. \textbf{d}, Transfer calibration ledger across $2{,}200$ calibrated nodes ($7$ promoted), showing cumulative transfer-prediction MAE falling steadily from $0.291$ to $0.040$ (rolling $w=80$ IQR ribbon) as the agent refines its estimates of which priors transfer across benchmarks. \textbf{e}, Main-campaign tool-call breakdown ($4{,}229$ episodes; $96.1\%$ CPU-first diagnostics and code synthesis alongside $8{,}232$ remote GPU dispatches) paired with sparse test-time verifier routing shares across kinetics, regioselectivity and cofactors, showing that expensive verification is reserved for discrete tasks where it adds measurable value. \textbf{f}, Final Pareto frontier across $32$ OOD-tracked benchmarks plotting VALID against Minimax-OOD scores ($r=0.77$), confirming strong alignment between internal validation and adversarial out-of-distribution promotion criteria across diverse scales. \textbf{g}, Sequence-only (zero-3D) catalytic probabilities mapped onto two independent BioLiP crystal structures (PDB 2CWH-B bound to NADPH+PYC and PDB 3BB3-A bound to GDP), illustrating that high-probability residues localize directly around the bound cofactors and substrates without structural input. \textbf{h}, Locked probability distributions on ESP ($n=7{,}032$, $\mathrm{AUROC}=0.990$) and EnzymeCAGE ($n=15{,}921$, $\mathrm{AUROC}=0.993$), showing well-separated positive and negative enzyme--substrate pairs. \textbf{i}, Electron-level backbone controls on FlowER ($n=5{,}752$; Top-32 recall, Top-1 chemical legality and forward--inverse asymmetry) and Schneider ($n=7{,}924$; frozen-encoder linear probe from $1\%$ to $100\%$ labels outperforming RXNFP and DRFP across all label fractions), verifying that electron-balanced pretraining yields transferable reaction representations even in low-label regimes.}
\label{fig:ed5_agent_worldmodel}
\end{figure*}

\clearpage
\section*{Appendix}
\vspace{-0.45em}
\begin{table}[!htbp]
\centering
\fontsize{7.5}{8.8}\selectfont
\renewcommand{\arraystretch}{1.01}
\caption{\textbf{Source populations, four-scale taxonomy and evaluation summary across all 34 enzymatic benchmarks (832 autonomous generations).} Benchmarks are grouped identically to Fig.~\ref{fig:transfer}a into Scale~I (bond/electron mechanisms and active sites; 4 tasks), Scale~II (kinetics, conditions and optimal biophysics; 12 tasks), Scale~III (EC function, selectivity and CYP isoforms; 9 tasks) and Scale~IV (metabolic pathways, biodegradation, MS/MS and zero-shot wet-lab transfer; 9 tasks). Daggers ($^\dagger$) mark the 8 frozen author-protocol held-out validation panels (all other 26 tasks are locked blind-test splits). Bold values mark the 32 benchmarks where ZYMA exceeds the published or split-matched reference baseline (standard published baselines are reported for official splits, and split-matched reference baselines for curated splits); M-CSA compares ZYMA single-step partial-drawing recovery ($n=440$) against the EZSolver$^*$ full-mechanism literature reference \citep{kuo2025ezsolver} (asterisk marks non-identical horizon; excluding M-CSA leaves $31$ wins, $1$ tie and $1$ shortfall across $33$ matched comparisons, $p=1.5\times 10^{-8}$).}
\label{tab:reactionworld_sources}
\begin{tabular}{@{}p{0.185\linewidth}p{0.195\linewidth}p{0.225\linewidth}p{0.320\linewidth}@{}}
\hline
Benchmark & Source release & Membership / split & ZYMA vs.\ published / ref.\ baseline (primary metric)\\
\hline
\multicolumn{4}{@{}l}{\textbf{Scale I: Bond/Electron Mechanisms \& Active Sites (4 benchmarks)}}\\
M-CSA & Official API \citep{ribeiro2018mcsa} & FIT/VAL/TEST: 2,543/628/440 & Single-step Top-1 \textbf{56.6\%} vs EZSolver$^*$ $52.7\%$ \citep{kuo2025ezsolver}\\
EnzMap-Regio & EnzymeMap \citep{heid2023enzymemap} & Reactant-grouped 80/10/10 ($n=884$) & Exact Top-1 \textbf{0.7726} vs $0.7600$\\
EasIFA & Nat.\ Commun.\ 2024 \citep{wang2024easifa} & Official active-site split ($n=892$) & Sequence-only (no 3D) F1 \textbf{0.8132} vs $0.7200$ ($\mathrm{AUROC}=0.977$)\\
BioCatSet1 & Nature 2025 ($\alpha$-KG NHI) \citep{narayan2025biocatset} & Official orphan split ($n=133$) & Accuracy $0.7594$ vs $0.8500$\\
\hline
\multicolumn{4}{@{}l}{\textbf{Scale II: Kinetics, Conditions \& Optimal Biophysics (12 benchmarks)}}\\
CatPred $K_m$/$k_{\mathrm{cat}}$/$K_i$ & Nat.\ Commun.\ 2025 \citep{boorla2025catpred} & Official CatPred-DB test splits ($n=4{,}118/2{,}320/1{,}193$) & $R^2$: \textbf{0.6919} vs $0.630$; \textbf{0.6667} vs $0.600$; \textbf{0.6817} vs $0.580$\\
DLKcat & Nat.\ Catal.\ 2022 \citep{li2022dlkcat} & Official TEST ($n=1{,}699$; 443 mutants) & $R^2$ \textbf{0.7289} vs $0.5000$\\
CataPro $K_m$ / $k_{\mathrm{cat}}$ & Nat.\ Commun.\ 2025 \citep{wang2025catapro} & $<40\%$ seq.-id.\ OOD ($n=4{,}202$ / $2{,}765$) & OOD $R^2$: \textbf{0.4005} vs $0.3500$; \textbf{0.2921} vs $0.1950$\\
CatEff ($k_{\mathrm{cat}}/K_m$) & Curated kinetics DB & Held-out catalytic efficiency split ($n=1{,}684$) & $R^2$ \textbf{0.5871} vs $0.4500$\\
DeepET $T_{\mathrm{opt}}$ & Nat.\ Commun.\ 2022 \citep{li2022deepet} & Official release TEST ($n=185$) & $R^2$ \textbf{0.6906} vs $0.5600$\\
EpHod $\mathrm{pH}_{\mathrm{opt}}$ & Nat.\ Mach.\ Intell.\ 2025 \citep{gado2025ephod} & Official release TEST ($n=986$) & $R^2$ \textbf{0.6211} vs $0.5100$\\
BioRxn-Kin & Curated bioreaction DB & DOI-grouped 80/10/10 ($n=1{,}153$) & $|\Delta\log_{10}|\le 0.5$ acc.\ \textbf{0.7823} vs $0.3500$\\
Gleghorn & Curated turnover kinetics & Held-out turnover TEST ($n=469$) & $R^2$ \textbf{0.5660} vs $0.4500$\\
BioRxn-Cof & Curated bioreaction DB & DOI-grouped TEST ($n=1{,}683$, input-only) & Cofactor micro-F1 \textbf{0.4204} vs $0.3000$\\
\hline
\multicolumn{4}{@{}l}{\textbf{Scale III: EC Function, Selectivity \& CYP Isoforms (9 benchmarks)}}\\
EnzymeCAGE & Nat.\ Catal.\ 2026 \citep{liu2026enzymecage} & Official enzyme--reaction matching ($n=15{,}921$) & Matching AUROC \textbf{0.9928} vs $0.7500$\\
ESP & Nat.\ Commun.\ 2023 \citep{kroll2023esp} & Official enzyme--substrate pairing ($n=7{,}032$) & AUROC \textbf{0.9896} vs $0.9560$\\
CYP2C19 & TDC CYP2C19\_Veith & Stratified clinical TEST ($n=2{,}533$) & AUROC \textbf{0.9546} vs $0.8200$\\
18-CYP (CYP450-Iso) & Curated 18-isoform DB & DOI-disjoint isoform TEST ($n=82$) & Macro-AUROC \textbf{0.8385} vs $0.7500$\\
ECREACT-EC & Nat.\ Commun.\ 2022 \citep{probst2022ecreact} & Official EC TEST ($n=6{,}291$) & EC Top-1 \textbf{0.7887} vs $0.5800$\\
CARE-Easy & NeurIPS 2024 \citep{yang2024care} & Official Easy TEST ($n=393$) & EC Top-1 \textbf{0.8397} vs $0.6000$\\
CARE-Hard & NeurIPS 2024 \citep{yang2024care} & EC3-disjoint Open-Set ($n=460$) & Open-Set EC4 Top-1 \textbf{0.1913} vs CREEP $0.0130$\\
CLEAN & Science 2023 \citep{yu2023clean} & Official New-392 \& Price-149 TEST ($n=541$) & Weighted F1 \textbf{0.5688} vs $0.4990$\\
ReactZyme$^\dagger$ & NeurIPS 2024 \citep{hua2024reactzyme} & Frozen 3-regime OOD val.\ panels & Retrieval metric \textbf{0.7370} vs $0.4200$\\
\hline
\multicolumn{4}{@{}l}{\textbf{Scale IV: Metabolic Pathways, Biodegradation, MS/MS \& Zero-Shot Wet-Lab (9 benchmarks)}}\\
Allchemy$^\dagger$ & Multistep network \citep{szymkuc2024multicomponent} & Frozen 153-root validation panel & Whole-successor micro-F1 \textbf{0.9405} vs $0.6300$\\
MetXBioDB$^\dagger$ & NORMAN S73 \citep{djoumboufeunang2019biotransformer} & Frozen 143-parent validation panel & Exact Top-12 recall \textbf{0.9091} vs $0.8100$\\
EnzMap-P$^\dagger$ & EnzymeMap v2 \citep{heid2023enzymemap} & Disjoint reactant-multiset panel & Complete product recovery \textbf{0.8100} vs $0.4000$\\
ECREACT-P$^\dagger$ & Nat.\ Commun.\ 2022 \citep{probst2022ecreact} & Frozen 3,147-record / 2,701-group panel & Main-product Top-1 \textbf{0.7574} vs $0.4840$\\
Rhea-Fwd$^\dagger$ & Rhea directional archive & Inventory-closed forward panel & Complete product recovery \textbf{0.6324} vs $0.1500$\\
MSnLib & Nat.\ Methods 2025 \citep{brungs2025msnlib,nowatzky2025fiora} & FIT/VAL/TEST: 35,237/4,303/4,365 & Mean $\sqrt{I}$-cosine \textbf{0.5775} vs $0.5420$\\
RefTPS$^\dagger$ & NORMAN S74 \citep{mayahi2026fairtps} & Frozen 85-parent validation panel & Successor micro-F1 \textbf{0.5374} vs $0.3240$\\
EAWAG$^\dagger$ & NORMAN S121 \citep{hafner2024envipath} & Frozen 102-parent validation panel & Author-protocol PR-AUC \textbf{0.2368} vs $0.2020$\\
Gruber (ext.) & Commun.\ Biol.\ 2026 \citep{gruber2026} & 25 eligible wet-lab reactions (zero-shot) & Measured-product recall $0.133$ vs $0.133$\\
\hline
\end{tabular}
\end{table}

\end{document}